\PassOptionsToPackage{table}{xcolor}

\documentclass[10pt,twocolumn,letterpaper]{article}

\usepackage[pagenumbers]{cvpr}

\usepackage{booktabs}
\usepackage{amsfonts}
\usepackage{amssymb}
\usepackage{siunitx}
\usepackage{multirow}
\usepackage{graphicx}
\usepackage{xcolor}
\usepackage{caption}
\usepackage{makecell}
\usepackage{pifont}
\usepackage{tabularx}
\usepackage{amsthm}

\newtheorem{proposition}{Proposition}

\theoremstyle{remark}
\newtheorem{remark}{Remark}

\definecolor{FSQPurple}{HTML}{6B3FA0}
\definecolor{grnAblDefault}{HTML}{EAF1F8}

\newcolumntype{G}{>{\centering\arraybackslash}X}

\DeclareRobustCommand{\fsqstar}{\textcolor{FSQPurple}{\ensuremath{\bigstar}}}

\newcommand{\grnAblYes}{\ensuremath{\checkmark}}
\newcommand{\grnAblNo}{\ensuremath{\times}}

\newcommand{\grnAblPanel}[4][0.32\textwidth]{\begin{minipage}[b]{#1}
        \setlength{\parskip}{0pt}\caption{\textbf{#2}}\label{#3}\par\noindent
        #4\end{minipage}}

\newcommand{\grnAblPad}[1]{\multicolumn{#1}{c}{\strut}\\
}

\definecolor{cvprblue}{rgb}{0.21,0.49,0.74}

\usepackage[
    pagebackref,
    breaklinks,
    colorlinks,
    allcolors=cvprblue
]{hyperref}

\def\confName{CVPR}
\def\confYear{2027}

\title{Generative Routing Networks for Image Tokenization and Generation}

\newcommand*{\githubURL}{https://github.com/WeiZ-cqu/GRNs}
\newcommand*{\huggingfaceURL}{https://huggingface.co/weiZH/GRNs}

\newcommand*{\projectLink}[3]{\ifdefempty{#1}{\href{about:blank}}{\href{#1}}{\raisebox{-0.17em}{\includegraphics[height=1.05em]{#2}}\hspace{0.3em}#3}}

\author{Wei Zhang\textsuperscript{1}\qquad
    Zhibin Zhang\textsuperscript{1}\qquad
    Yunkang Tao\textsuperscript{2,3}\qquad
    Tao Huang\textsuperscript{1}\\[0.15em]
    Yi Wang\textsuperscript{1}\qquad
    Jiang Huang\textsuperscript{4}\qquad
    Xiaohong Zhang\textsuperscript{1}\\[0.4em]
    {\small \textsuperscript{1}Chongqing University\qquad
            \textsuperscript{2}Harbin Institute of Technology\qquad
            \textsuperscript{3}Great Bay University}\\
    {\small \textsuperscript{4}Chongqing Innovation Center of Industrial Big-Data}\\[0.2em]
    {\small
        \projectLink{\githubURL}{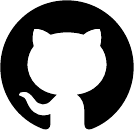}{GitHub}\qquad
        \projectLink{\huggingfaceURL}{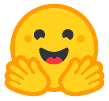}{Hugging Face}}}

\hypersetup{
    pdftitle={\thetitle},
    pdfauthor={Wei Zhang, Zhibin Zhang, Yunkang Tao, Tao Huang, Yi Wang, Jiang Huang, Xiaohong Zhang}
}

\begin{document}

\AddToHookNext{cmd/@maketitle/after}{\vspace{-12pt}}
\maketitle

\begin{abstract}
Discrete visual tokenizers typically supply quantized features at the decoder input,
leaving open how a fixed coding budget should guide reconstruction across depth.
We propose Generative Routing Networks (GRNs),
which represent images as discrete computational trajectories.
Routing tokens select learned transformations across decoder layers,
reconstructing images from a shared, image-independent state.
This routing representation supports two settings.
(i) GRNTok uses an encoder to infer fixed-rate trajectories for perceptual reconstruction
and downstream generation;
and (ii) likelihood-based GRNs use variational optimization to infer trajectories
with image-dependent coding rates for density estimation.
Scaling the coding budget and decoder capacity enables GRNTok
to achieve a reconstruction FID of $0.62$ on ImageNet-1K at 256×256 resolution.
Beyond reconstruction, GRNTok supports competitive class-conditional synthesis
with both masked and autoregressive priors, while likelihood-based GRNs
demonstrate promising density estimation performance
across multiple benchmarks.
\end{abstract}

\section{Introduction}
\label{sec:intro}

\begin{figure}[t]
    \centering
    \includegraphics[width=\linewidth]{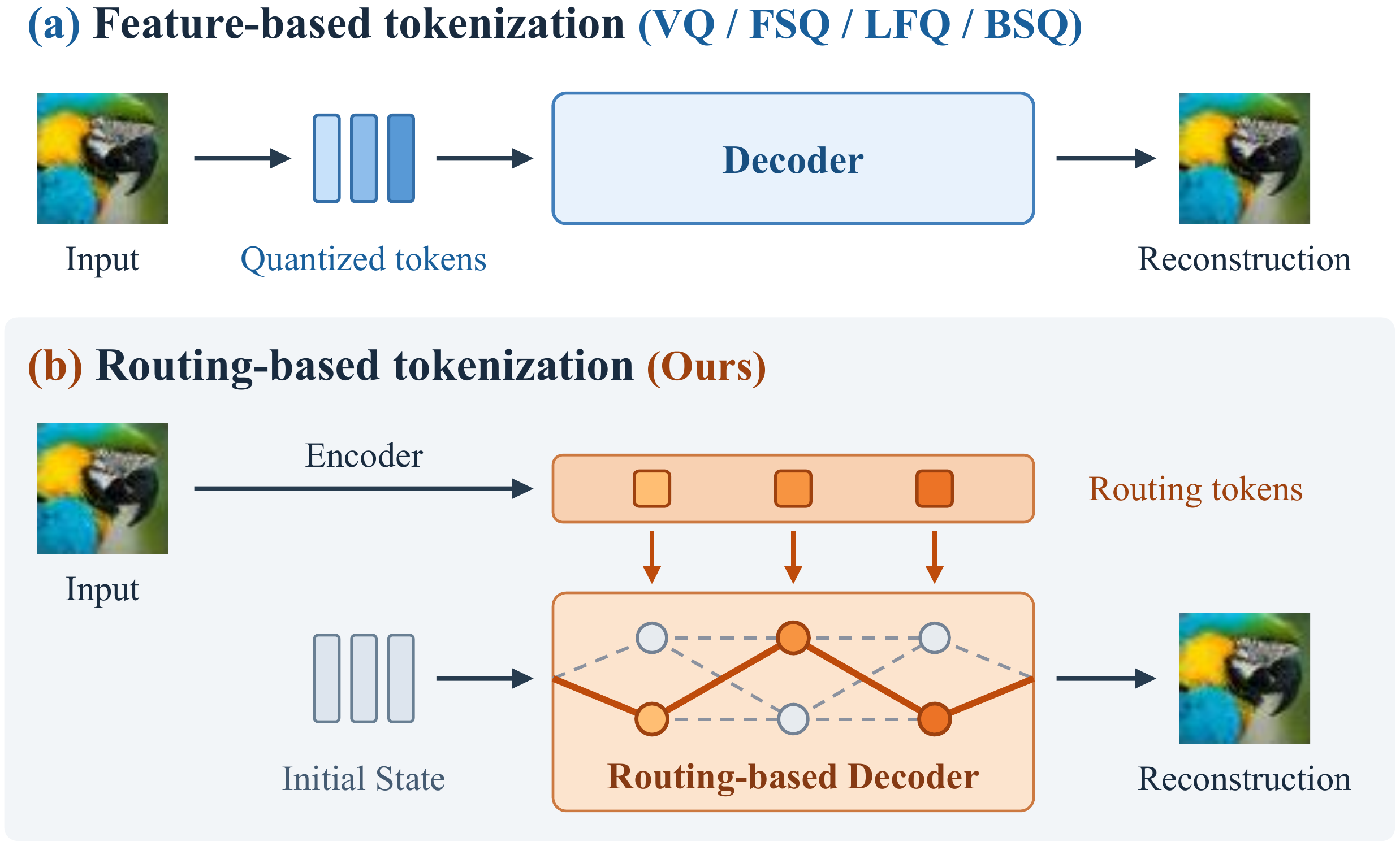}
    \caption{\textbf{Feature-based and routing-based visual tokenization.} (a) Quantized tokens as decoder's input features for reconstruction. (b) Routing tokens as decisions specifying the routing-based decoder's computational trajectory for reconstruction.}
    \vspace{-15pt}
    \label{fig:outline}
\end{figure}

Discrete visual tokenizers map images into grid of tokens, bridging raw pixels and downstream generative models~\cite{DBLP:conf/nips/OordVK17,DBLP:conf/cvpr/EsserRO21,DBLP:conf/cvpr/ChangZJLF22}. Within a fixed bit budget, reconstruction quality hinges on the decoder’s ability to transform these bits back into an image. Prior work has focused largely on how the tokens themselves are constructed, spanning learned codebooks (VQ~\cite{DBLP:conf/nips/OordVK17}), scalar and binary quantizers (FSQ~\cite{DBLP:conf/iclr/MentzerMAT24}, LFQ~\cite{DBLP:conf/iclr/YuLGVSMCGGHG0ER24}, BSQ~\cite{DBLP:conf/iclr/0006XK25}), and residual hierarchies~\cite{DBLP:conf/cvpr/LeeKKCH22}. Yet all of these methods feed the token to the decoder as a static feature vector at the input layer (Fig.~\ref{fig:outline}(a)). The token fixes the starts, while the subsequent transformations remain identical for every image. This leaves a basic question open: \textit{is a fixed coding budget better spent telling the decoder how to start, or how to compute?}

\begin{figure}[t]
    \centering
    \includegraphics[width=1.0\linewidth]{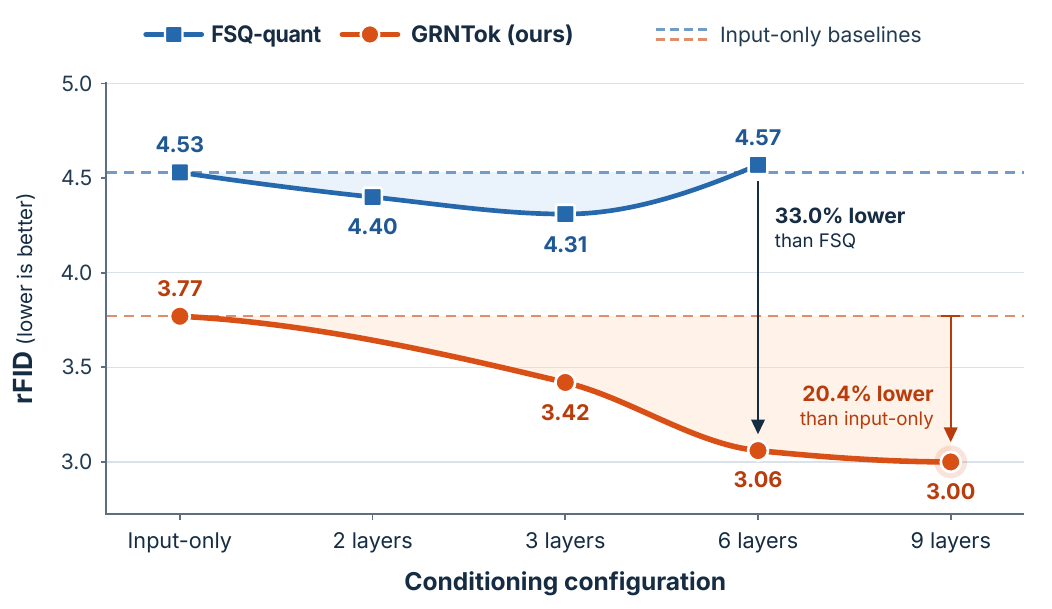}
\caption{\textbf{Effect of layerwise token injection on reconstruction quality.}
FSQ distributes bits across layers via feature injection, whereas GRNTok allocates them through routing mechanism.}
\vspace{-15pt}
    \label{fig:pre_exp}
\end{figure}

Pilot experiments indicate that injecting feature-based tokens into intermediate decoder layers under a fixed coding budget yields only modest, non-monotonic improvements over input-only conditioning (Fig.~\ref{fig:pre_exp}). Recognizing that these tokens still influence reconstruction through quantized features, we therefore explore whether discrete codes more directly specify the computation executed during reconstruction. We introduce \textbf{Generative Routing Networks (GRNs)}, which implement conditional computation through a routing mechanism. Each routed layer contains $K$ learnable transformation modules, with a router determining which module to execute. The resulting sequence of module selections defines a \textit{computational trajectory} that serves as the discrete image representation (Fig.~\ref{fig:outline}(b)) and guides the decoder across layers from a shared, image-independent initial state to reconstruct image.

We instantiate this concept as GRNTok for visual tokenization and empirically demonstrate that shifting from feature-based to routing-based representation is beneficial. As shown in Fig. ~\ref{fig:pre_exp}, by replacing quantized features with routing mechanism solely at the input reduced rFID by 16.8\% (GRNTok input-only vs. FSQ~\cite{DBLP:conf/iclr/MentzerMAT24} input-only) at 18 bits per patch on ImageNet-100. Distributing these bits across deeper routed layers yields steady gains across configurations, whereas FSQ feature injection produces non-monotonic results. On the other hand, GRNTok also introduces another scaling axis for visual tokenization. Within a fixed backbone, increasing the number of transformation modules or routed layers jointly expands the coding budget and total decoder parameters, allowing the decoder to leverage this expanded capacity without a proportional increase in active parameters through sparse routing (Fig.~\ref{fig:grntok_scale}).

Treating the computational trajectory as a latent variable allows GRN to function as a generative model once equipped with a trajectory prior. We explore two operating regimes within the same representation. \textbf{(I)} In the fixed rate setting, GRNTok is trained for perceptual reconstruction under a target coding budget, after which a prior generator models the resulting trajectories. \textbf{(II)} In the learned rate setting, the prior placed in each routing layer is determined by the decoder's current state. Here, the prior, variational posterior, and decoder are trained jointly via the evidence lower bound (ELBO)~\cite{DBLP:journals/corr/KingmaW13}, omitting perceptual or adversarial loss as well as any separate generator. This variational regime evaluates the representation on its own merits, and demonstrate that GRN is an effective density estimator.

Evaluated against modern tokenizers with matched coding budgets, architectures, and parameters, GRNTok delivers consistent gains in reconstruction fidelity. Expanding the bit budget alongside decoder capacity further improves performance, bringing rFID down to $0.62$ at $64$ bits per patch on $256\times256$ ImageNet-1K. Both masked and autoregressive generators trained on GRNTok trajectories achieve competitive class-conditional synthesis validating the effectiveness
of routing representations for downstream image generation. Training likelihood-based GRNs through the ELBO alone also yields competitive likelihoods on MNIST, CIFAR-10, and CelebA, indicating that discrete computational trajectories are equally viable for density estimation.
In summary, our main contributions are as follows:
\begin{itemize}
    \item We introduce GRNs framework,
    a paradigm for discrete image representation that
    describes an image through the computational trajectory
    that reconstructs it.

    \item We develop GRNTok for perceptual visual tokenization
    and likelihood-based GRNs for density estimation,
    unifying downstream generation and joint variational
    modeling within a shared trajectory representation.

    \item We demonstrate reconstruction gains under matched
     budgets, favorable capacity scaling,
    and competitive synthesis performance, alongside promising likelihood results across several benchmarks.
\end{itemize}

\section{Related Work}
\label{sec:related_work}

\noindent\textbf{Discrete Visual Tokenization.} Visual tokenizers learn compact discrete representations for image reconstruction and autoregressive or masked generation~\cite{DBLP:conf/cvpr/EsserRO21,DBLP:conf/cvpr/ChangZJLF22}. VQ-VAE~\cite{DBLP:conf/nips/OordVK17,DBLP:conf/cvpr/EsserRO21,DBLP:conf/cvpr/ChangZJLF22} and VQGAN~\cite{DBLP:conf/cvpr/EsserRO21} learn vector codebooks, while subsequent methods explore alternative quantization structures. FSQ~\cite{DBLP:conf/iclr/MentzerMAT24} discretizes scalar components into fixed levels, LFQ~\cite{DBLP:conf/iclr/YuLGVSMCGGHG0ER24} uses binary codes without a learned embedding lookup, and BSQ~\cite{DBLP:conf/iclr/0006XK25} performs binary quantization on a normalized hypersphere. Other advances improve codebook optimization and utilization~\cite{DBLP:conf/iccv/ShiLGYSW25}, refine feature approximation through residual quantization~\cite{DBLP:conf/cvpr/LeeKKCH22}, or compress images into one-dimensional token sequences~\cite{DBLP:conf/nips/YuWDSCC24}.
These developments primarily focus on constructing and organizing quantized features.
GRN links discrete tokens to transformations across decoder layers,
thereby incorporating reconstruction computation into the encoded representation.

\begin{figure*}[t]
    \centering
    \includegraphics[width=1.0\textwidth]{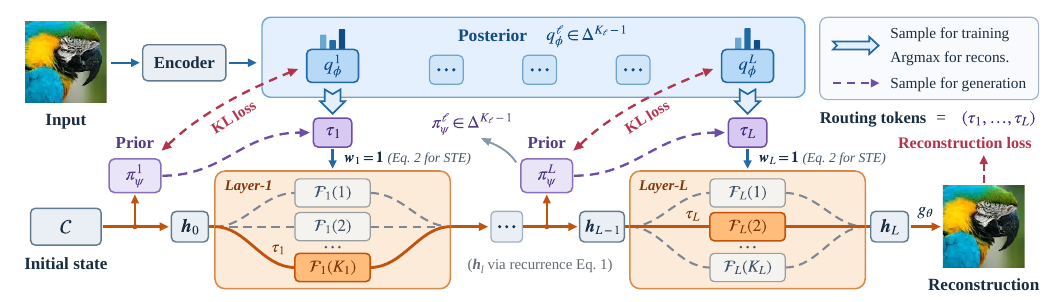}
\caption{\textbf{Network architecture of GRN}, shown for a single coding unit with one routing decision per layer.
\textbf{$\bullet$ Encoder \& posterior.}
The encoder maps an input image to categorical posteriors $q_\phi^\ell$ over the layerwise routing decisions.
Decisions are sampled from these distributions during training, with gradients passed through the straight-through weights $\mathbf{w}_\ell$, while their most probable choices define a deterministic trajectory for reconstruction.
\textbf{$\bullet$ Decoder \& prior.}
The decoder executes the selected trajectory from a shared, image-independent initial state $\mathbf{c}$, with each decision selects one learned transformation module $\mathcal{F}$, and the output head $g_\theta$ maps the final state to the image, so the decisions are the decoder's only image-dependent input.
In the likelihood-based GRN (Sec.~\ref{sec:likelihood}), a prior $\pi_\psi^\ell$ is additionally predicted from the evolving decoder state; which is matched to the posterior through the KL loss during training.
}
\vspace{-8pt}
    \label{fig:framework}
\end{figure*}

\noindent\textbf{Conditional Computation.} Sparse mixture-of-experts (MoE) models expand parameter capacity through selective activation without a proportional increase in computation~\cite{DBLP:conf/iclr/ShazeerMMDLHD17}. V-MoE~\cite{DBLP:conf/nips/RiquelmePMNJPKH21} extends this principle to visual recognition. Concurrent work on MoETok~\cite{guo2026moetok} brings sparse routing to visual tokenization by replacing encoder feed-forward layers with expert modules and quantizing the resulting query features. Here, routing governs feature extraction in the encoder, while quantized features serve as the decoder input.
GRNTok assigns routing a different role. Instead of using routing as an internal processing step, our approach treats the discrete sequence of decoder module selections predicted by the encoder as the image representation. Reconstructing the image by executing this trajectory from an initial state naturally links the discrete coding budget to the activated decoder capacity.

\noindent\textbf{Hierarchical Generative Modeling.} Hierarchical VAEs such as NVAE~\cite{DBLP:conf/nips/VahdatK20}, VDVAE~\cite{DBLP:conf/iclr/Child21}, and Efficient-VDVAE~\cite{DBLP:journals/corr/abs-2203-13751} generate images top-down through continuous latents with state-dependent priors. Our likelihood-based GRN shares this structure, but replaces each Gaussian latent with a categorical choice over transformations.  Closer to our approach, Discrete Distribution Networks (DDNs)~\cite{DBLP:conf/iclr/Yang25a} generate $K$ candidate images per layer and propagate the one nearest the target, using the selected indices as the code. GRNs differ from DDNs in three ways. First, codes specify hidden-state transformations rather than candidate images. Second, a learned encoder predicts the full trajectory, avoiding target-dependent, layer-wise search. Third, a state-dependent trajectory prior is trained jointly with the encoder and decoder via the ELBO, replacing uniform branch sampling. Further comparisons refer to the Appendix.

\section{Method}

\subsection{Images as Computational Trajectories}
\label{sec:trajectory}

We represent an image through discrete routing decisions
that specify the transformations executed during decoding,
as illustrated in Fig.~\ref{fig:framework}.
Let $\mathbf{x}\in\mathbb{R}^{H\times W\times C}$ denote
an input image.
For clarity, we treat the entire image as a single coding
unit and defer the spatial extension to
Sec.~\ref{sec:grntok}.

\noindent\textbf{Routing decoder.}
A decoder parameterized by $\theta$ contains $L$ routed
layers, each equipped with a bank of $K_\ell$ learnable
transformation modules
$\{\mathcal{F}^{\theta}_{\ell,k}\}_{k=1}^{K_\ell}$.
A routing decision $\tau_\ell\in\{1,\ldots,K_\ell\}$
selects the module applied at layer $\ell$.
Starting from an image-independent initial state
$\mathbf{h}_0=\mathbf{c}$, decoding proceeds through
weighted transformations
\begingroup
\setlength{\abovedisplayskip}{5pt}
\setlength{\belowdisplayskip}{5pt}
\setlength{\abovedisplayshortskip}{5pt}
\setlength{\belowdisplayshortskip}{5pt}
\begin{equation}
\begin{aligned}
\mathbf{h}_{\ell}
&=
\sum_{k=1}^{K_\ell}
w_{\ell,k}\,
\mathcal{F}^{\theta}_{\ell,k}
(\mathbf{h}_{\ell-1}), \\
D_\theta(\boldsymbol{\tau})
&=
g_\theta(\mathbf{h}_L),
\end{aligned}
\label{eq:decoder}
\end{equation}
\endgroup
where $\mathbf{w}_\ell$ denotes differentiable routing
weights defined in Eq.~\eqref{eq:ste}, whose one-hot
forward values select module $\tau_\ell$.
Here, $\mathbf{h}_\ell$ is the intermediate decoder state,
and $g_\theta$ maps the terminal state into image space.
We emphasize that the transformation module can be instantiated as an expert network or a lightweight embedding.
The ordered decisions
$\boldsymbol{\tau}=(\tau_1,\ldots,\tau_L)$ define a
\emph{computational trajectory} and constitute the
discrete image representation.

\noindent\textbf{Routing encoder.}
An encoder parameterized by $\phi$ predicts categorical
routing distributions
$q^\ell_\phi(\cdot\mid\mathbf{x})
\in\Delta^{K_\ell-1}$
over the candidate transformation modules at each routed layer.
Deterministic tokenization selects
$\hat{\tau}_\ell
=\operatorname*{arg\,max}_k
q^\ell_\phi(k\mid\mathbf{x})$,
yielding the reconstruction
$\hat{\mathbf{x}}=D_\theta(\hat{\boldsymbol{\tau}})$.

\noindent\textbf{Differentiable training.}
During training, routing decisions are sampled using
straight-through Gumbel--Softmax
\cite{DBLP:conf/iclr/JangGP17}
enabling efficient end-to-end optimization. We define
$\widetilde{\mathbf{w}}_\ell
=\operatorname{softmax}
((\log q^\ell_\phi(\cdot\mid\mathbf{x})
+\boldsymbol{\epsilon}_\ell)/T)$
and construct
\begingroup
\setlength{\abovedisplayskip}{3pt}
\setlength{\belowdisplayskip}{3pt}
\setlength{\abovedisplayshortskip}{3pt}
\setlength{\belowdisplayshortskip}{3pt}
\begin{equation}
\mathbf{w}_\ell
=
\operatorname{onehot}
\bigl(\operatorname*{arg\,max}_k
\widetilde{w}_{\ell,k}\bigr)
+
\widetilde{\mathbf{w}}_\ell
-
\operatorname{sg}
(\widetilde{\mathbf{w}}_\ell),
\label{eq:ste}
\end{equation}
\endgroup
where $\epsilon_{\ell,k}\overset{\mathrm{i.i.d.}}{\sim}
\mathrm{Gumbel}(0,1)$, $T>0$ is the temperature, and
$\operatorname{sg}$ denotes stop-gradient.
During training, all transformation modules are evaluated to compute
surrogate gradients for the encoder via relaxed
routing weights, while only the selected expert contributes
to each layer's forward output.
At inference, these auxiliary evaluations are omitted,
and decoding executes one expert per routed layer.

This formulation yields a nominal trajectory budget of
$b=\sum_{\ell=1}^{L}\log_2 K_\ell$ bits per coding unit.
This trajectory representation supports both fixed-rate
and learned-rate instantiations, which we discuss below.

\subsection{GRNTok for Visual Tokenization}
\label{sec:grntok}

We first instantiate computational trajectories as a fixed-rate visual tokenizer, called GRNTok. Partitioning an image into $N$ patches, GRNTok assigns
each patch a trajectory of $L$ routing decisions under a
$b$-bit budget, yielding an $N\times L$ discrete
representation with a total coding cost of $Nb$ bits.

\begin{table}[t]
    \centering
\caption{
    \textbf{Controlled evaluation of modern visual tokenizers on
    ImageNet-1K $128\times128$.}
    Reconstruction performance is evaluated under a fixed
    18-bit coding budget per patch, with the same backbone, MoE layout and comparable total parameters.
}
    \label{tab:controlled_tokenization}

    \small
    \setlength{\tabcolsep}{3pt}
    \renewcommand{\arraystretch}{1.12}

    \begin{tabular*}{\linewidth}{@{\extracolsep{\fill}}lccccc@{}}
        \toprule
        Method
        & rFID$\downarrow$
        & LPIPS$\downarrow$
        & PSNR$\uparrow$
        & SSIM$\uparrow$
        & \shortstack{Usage} \\
        \specialrule{0.5pt}{0pt}{0pt}
        \specialrule{0.5pt}{1pt}{0pt}
        VQ~\cite{DBLP:conf/nips/OordVK17}
        & 2.24 & 0.072 & 22.65 & 0.70 & 5.56\% \\
        FSQ~\cite{DBLP:conf/iclr/MentzerMAT24}
        & 1.67 & 0.065 & 24.32 & 0.74 & \textbf{99.88\%} \\
        LFQ~\cite{DBLP:conf/iclr/YuLGVSMCGGHG0ER24}
        & 1.64 & 0.069 & 23.58 & 0.72 & 93.77\% \\
        BSQ~\cite{DBLP:conf/iclr/0006XK25}
        & 1.60 & 0.065 & 23.74 & 0.72 & 96.84\% \\
        \midrule
        \textbf{GRNTok}
        & \textbf{1.54}
        & \textbf{0.062}
        & \textbf{24.39}
        & \textbf{0.76}
        & 92.91\% \\
        \bottomrule
    \end{tabular*}

    \vspace{-8pt}
\end{table}

\noindent\textbf{Architecture.}
As a spatial extension of Fig. ~\ref{fig:framework},
we adopt ViT-B encoder with a shared projector and $L$ routing heads
to predict the categorical routing distributions $q^\ell_{\phi,n}$.
The decoder is implemented as an MoE Transformer~\cite{DBLP:conf/iclr/ShazeerMMDLHD17},
with fixed positional embeddings as input.
Each routed layer combines shared self-attention with
$K$ expert feed-forward networks, allowing patches to
select distinct expert while exchanging spatial
information through attention.
We place the routing in the first $L$ layers based on ablation studies,
and the remaining Transformer layers are treated as $g_\theta$, which results in a nominal bit budget of $b = L\log_2 K$ for each patch. Details refer to the Appendix.

\noindent\textbf{Routing regularization.}
Under a fixed nominal budget, joint trajectory entropy
depends on both layerwise marginal entropies and
cross-layer statistical dependence.
Load balancing~\cite{DBLP:journals/jmlr/FedusZS22}
regulates marginal expert usage but does not explicitly
constrain the latter.
We therefore introduce a tractable regularizer on
pairwise dependence under the routing posterior
aggregated over images and spatial locations.
Specifically, we estimate
$\bar q_{\ell m}(k,k')
=\mathbb{E}_{\mathbf{x},n}
[q^\ell_{\phi,n}(k\mid\mathbf{x})
q^m_{\phi,n}(k'\mid\mathbf{x})]$
from the encoder's soft routing probabilities within
each mini-batch, with $\bar q_\ell$ and $\bar q_m$
denoting the corresponding marginals.
The resulting population-level mutual-information
penalty is
\begingroup
\setlength{\abovedisplayskip}{5pt}
\setlength{\belowdisplayskip}{5pt}
\setlength{\abovedisplayshortskip}{5pt}
\setlength{\belowdisplayshortskip}{5pt}
\begin{equation}
    \mathcal{L}_{\mathrm{MI}}
    =
    \mathbb{E}_{\ell<m}
    \left[
        D_{\mathrm{KL}}
        \left(
            \bar{q}_{\ell m}
            \,\middle\|\,
            \bar{q}_{\ell}\otimes\bar{q}_{m}
        \right)
    \right].
\label{eq:routing_mi}
\end{equation}
\endgroup
In practice, using $\mathcal{L}_{\mathrm{MI}}$ as the regularization term is sufficient, and additional explicit load balancing losses yields no further improvement in our experiment (Table~\ref{tab:abl_regularization}).

\noindent\textbf{Training objective.}
Under the prescribed coding budget, the final loss for the GRNTok is defined as
\begingroup
\setlength{\abovedisplayskip}{5pt}
\setlength{\belowdisplayskip}{5pt}
\setlength{\abovedisplayshortskip}{5pt}
\setlength{\belowdisplayshortskip}{5pt}
\begin{equation}
\mathcal{L}_{\mathrm{tok}}
=
\mathcal{L}_{\mathrm{rec}}
+\lambda_{\mathrm{perc}}\mathcal{L}_{\mathrm{perc}}
+\lambda_{\mathrm{adv}}\mathcal{L}_{\mathrm{adv}}
+\lambda_{\mathrm{MI}}\mathcal{L}_{\mathrm{MI}},
\label{eq:tok}
\end{equation}
\endgroup
combining pixelwise $\ell_1$ reconstruction, perceptual,
and adversarial losses with routing regularization.

To generate images, we freeze GRNTok and train a separate prior model on
deterministic trajectories using a masked
Transformer~\cite{DBLP:conf/cvpr/ChangZJLF22} or an adapted autoregressive
model~\cite{DBLP:journals/corr/abs-2602-09024}.
The former iteratively unmasks routing tokens, while
the latter generates spatial locations autoregressively
and models their routing tokens with a masked head.
Both produce an $N\times L$ routing trajectory grid, which the
frozen decoder executes to synthesize an image.

\subsection{Likelihood-Based GRNs for Generation}
\label{sec:likelihood}

GRNTok prescribes the rate and fits a separate prior over trajectories afterwards. In contrast, we show that a likelihood-based GRN operates in a learned-rate regime and simultaneously serves as a density estimator: it treats $\boldsymbol{\tau}$ as a discrete latent variable and jointly learns the rate and reconstruction through the evidence lower bound (ELBO) alone.

\noindent\textbf{Variational learning.}
Since each intermediate decoder state is fully determined
by the preceding routing decisions, the trajectory prior
factorizes across routed layers as
\begingroup
\setlength{\abovedisplayskip}{3pt}
\setlength{\belowdisplayskip}{3pt}
\setlength{\abovedisplayshortskip}{3pt}
\setlength{\belowdisplayshortskip}{3pt}
\begin{equation}
p_{\theta,\psi}(\boldsymbol{\tau})
=
\prod_{\ell=1}^{L}
\pi_\psi^\ell
\bigl(
\boldsymbol{\tau}_\ell
\mid
\mathbf{h}_{\ell-1}(\boldsymbol{\tau}_{<\ell})
\bigr),
\label{eq:routing_prior}
\end{equation}
\endgroup
where $\pi_\psi^\ell$ is the product of positionwise
categorical probabilities, and the dependence on $\theta$
arises through the decoder states.
The terminal state parameterizes an observation
distribution $p_\theta(\mathbf{x}\mid\boldsymbol{\tau})$,
yielding the marginal likelihood
\begingroup
\setlength{\abovedisplayskip}{3pt}
\setlength{\belowdisplayskip}{3pt}
\setlength{\abovedisplayshortskip}{3pt}
\setlength{\belowdisplayshortskip}{3pt}
\begin{equation}
p_{\theta,\psi}(\mathbf{x})
=
\sum_{\boldsymbol{\tau}}
p_{\theta,\psi}(\boldsymbol{\tau})
p_\theta(\mathbf{x}\mid\boldsymbol{\tau}).
\label{eq:routing_likelihood}
\end{equation}
\endgroup
Thus, each computational trajectory specifies a mixture
component of the marginal image distribution, whose
probability is assigned by the sequential routing prior.

Exact likelihood optimization is intractable as it
requires summing over exponentially many trajectories.
We therefore introduce the state-conditioned variational posterior
$q_\phi(\boldsymbol{\tau}\mid\mathbf{x})
=\prod_{\ell=1}^{L}
q_\phi^\ell(\boldsymbol{\tau}_\ell
\mid\mathbf{x},\mathbf{h}_{\ell-1})$,
and optimize the resulting lower bound on the marginal
log-likelihood
\begingroup
\setlength{\abovedisplayskip}{3pt}
\setlength{\belowdisplayskip}{3pt}
\setlength{\abovedisplayshortskip}{3pt}
\setlength{\belowdisplayshortskip}{3pt}
\begin{equation}
\begin{aligned}
&\mathcal{L}_{\mathrm{ELBO}}(\mathbf{x})
=
\mathbb{E}_{q_\phi(\boldsymbol{\tau}\mid\mathbf{x})}
\bigl[\log p_\theta(\mathbf{x}\mid\boldsymbol{\tau})\bigr]
\\
&\quad -
\sum_{\ell=1}^{L}
\mathbb{E}_{q_\phi(\boldsymbol{\tau}_{<\ell}\mid\mathbf{x})}
\Bigl[
D_{\mathrm{KL}}\!\Bigl(
q_\phi^\ell(\cdot\mid\mathbf{x},\mathbf{h}_{\ell-1})
\,\big\|\,
\pi_\psi^\ell(\cdot\mid\mathbf{h}_{\ell-1})
\Bigr)
\Bigr].
\end{aligned}
\label{eq:routing_elbo}
\end{equation}
\endgroup
The first term is the reconstruction log-likelihood, and the KL
terms, which sum to the image-dependent rate, align the posterior
with the routing prior along the trajectory.
In place of Eq.~\eqref{eq:ste}, ELBO optimization uses a
straight-through estimator~\cite{DBLP:journals/corr/BengioLC13} applied to the posterior
probabilities.

\begin{table*}[t]
    \centering
    \caption{
        \textbf{Image reconstruction on ImageNet-1K at
        $256\times256$ resolution.}
        Bits denotes the fixed-length budget per spatial location or
        latent slot across all groups or routing layers.
        $d_q$ is the dimension of a learned codebook vector, where applicable.
        Training excludes backbone pretraining and generation-model training.
        GRNTok reports active / total parameters, and SD-VQGAN trained on OpenImages.
    }
    \label{tab:main_reconstruction}

    \small
    \setlength{\tabcolsep}{3.8pt}
    \renewcommand{\arraystretch}{1.14}

    \resizebox{\textwidth}{!}{\begin{tabular}{@{}c|lcr|crrc|rrrr@{}}
        \toprule

        \rowcolor{gray!12}
        \multicolumn{4}{c|}{\textbf{Tokenizer}}
        & \multicolumn{4}{c|}{\textbf{Representation \& Training}}
        & \multicolumn{4}{c}{\textbf{Evaluation}} \\

        \cmidrule(lr){1-4}
        \cmidrule(lr){5-8}
        \cmidrule(l){9-12}

        \rowcolor{gray!6}
        \textbf{Type}
        & \textbf{Method}
        & \textbf{Encoder}
        & \textbf{Params.}
        & \textbf{Latent size}
        & \textbf{Bits}
        & $\boldsymbol{d_q}$
        & \textbf{Training}
        & \textbf{rFID}$\downarrow$
        & \textbf{PSNR}$\uparrow$
        & \textbf{SSIM}$\uparrow$
        & \textbf{Usage}$\uparrow$ \\
        \midrule

        \multirow{10}{*}{\textbf{VQ}}
        & VQGAN~\cite{DBLP:conf/cvpr/EsserRO21}
        & CNN & 72.1M$^{\ast}$
        & $16\times16$ & 10 & 256 & --
        & 7.94 & 19.40 & 0.500 & 49.0\% \\

        & VQGAN~\cite{DBLP:conf/cvpr/EsserRO21}
        & CNN & 76.1M$^{\ast}$
        & $16\times16$ & 14 & 256 & --
        & 4.98 & 19.90 & 0.510 & 5.9\% \\

        & SD-VQGAN~\cite{DBLP:conf/cvpr/RombachBLEO22}
        & CNN & 69.6M$^{\ast}$
        & $16\times16$ & 14 & 8 & --
        & 5.15 & 20.83 & 0.540 & -- \\

        & MaskGIT~\cite{DBLP:conf/cvpr/ChangZJLF22}
        & CNN & 54M
        & $16\times16$ & 10 & 256 & --
        & 2.28 & -- & -- & -- \\

        & LlamaGen~\cite{DBLP:journals/corr/abs-2406-06525}
        & CNN & 72M
        & $16\times16$ & 14 & 8 & 40 ep.
        & 2.19 & 20.79 & 0.675 & 97.0\% \\

        & VQGAN-LC~\cite{DBLP:conf/nips/ZhuWLC24}
        & CNN & --
        & $16\times16$ & 17 & 8 & 20 ep.
        & 2.62 & 23.80 & 0.589 & 99.9\% \\

        & TiTok-B-64~\cite{DBLP:conf/nips/YuWDSCC24}
        & ViT-B & 204.8M$^{\ast}$
        & 64 & 12 & 12 & 1.5M steps
        & 1.70 & -- & -- & -- \\

        & IBQ~\cite{DBLP:conf/iccv/ShiLGYSW25}
        & CNN & 111.0M$^{\ast}$
        & $16\times16$ & 14 & 256 & 330 ep.
        & 1.37 & -- & -- & 96.0\% \\

        & IBQ~\cite{DBLP:conf/iccv/ShiLGYSW25}
        & CNN & 173.9M$^{\ast}$
        & $16\times16$ & 18 & 256 & 330 ep.
        & 1.00 & -- & -- & 84.0\% \\

        \midrule

        \multirow{5}{*}{\textbf{LFQ}}
        & MAGVIT-v2~\cite{DBLP:conf/iclr/YuLGVSMCGGHG0ER24}
        & CNN & 116M
        & $16\times16$ & 18 & N/A & 270 ep.
        & 1.16 & -- & -- & 100.0\% \\

        & Open-MAGVIT2~\cite{DBLP:journals/corr/abs-2409-04410}
        & CNN & 115.1M$^{\ast}$
        & $16\times16$ & 18 & N/A & 270 ep.$^{\ast}$
        & 1.17 & 22.64 & -- & 100.0\% \\

        & MaskBit~\cite{DBLP:journals/tmlr/WeberYYDSCC24}
        & CNN & 54M
        & $16\times16$ & 14 & N/A & 1.35M steps
        & 1.37 & 21.50 & 0.560 & 100.0\% \\

        & MaskBit~\cite{DBLP:journals/tmlr/WeberYYDSCC24}
        & CNN & 54M
        & $16\times16$ & 18 & N/A & 1.35M steps
        & 1.16 & 22.00 & 0.590 & 50.0\% \\

        & MergeVQ (G+R)~\cite{DBLP:conf/cvpr/LiZWT000XLW025}
        & Hybrid & 146.1M$^{\ast}$
        & $16\times16$ & 18 & N/A & 270 ep.
        & 1.12 & -- & -- & 99.0\% \\

        \midrule

        \multirow{3}{*}{\textbf{FSQ}}
        & FSQ$^{\dagger}$~\cite{DBLP:conf/iclr/MentzerMAT24,DBLP:conf/nips/00010ZF0K24}
        & CNN & --
        & $16\times16$ & 13 & N/A & 260k steps
        & 4.96 & -- & -- & 100.0\% \\

        & BAR-FSQ$^{\ddagger}$~\cite{DBLP:journals/corr/abs-2602-09024}
        & ViT-SO & $>400$M
        & $16\times16$ & 18 & N/A & 40 ep.
        & 0.93 & -- & -- & -- \\

        & BAR-FSQ$^{\ddagger}$~\cite{DBLP:journals/corr/abs-2602-09024}
        & ViT-SO & $>400$M
        & $16\times16$ & 64 & N/A & 40 ep.
        & 0.50 & -- & -- & -- \\

        \midrule

        \multirow{2}{*}{\textbf{BSQ}}
        & BSQ~\cite{DBLP:conf/iclr/0006XK25}
        & ViT-B & 174.8M$^{\ast}$
        & $32\times32$ & 18 & N/A & 1M steps
        & 1.14 & 25.36 & 0.758 & -- \\

        & BSQ~\cite{DBLP:conf/iclr/0006XK25}
        & ViT-B & 174.8M$^{\ast}$
        & $32\times32$ & 36 & N/A & 1M steps
        & 0.41 & 27.88 & 0.841 & -- \\

        \midrule

        \rowcolor{blue!6}
        & \textbf{GRNTok (ours)}
        & ViT-B & $178.7$M / $377.1$M
        & $16\times16$ & 18 & N/A & 150 ep.
        & 1.13 & 23.03 & 0.636 & 88.0\% \\

        \rowcolor{blue!6}
        & \textbf{GRNTok (ours)}
        & ViT-B & $178.8$M / $575.5$M
        & $16\times16$ & 36 & N/A & 150 ep.
        & 0.76 & 24.89 & 0.720 & -- \\

        \rowcolor{blue!6}
        \multirow{-3}{*}{\textbf{Routing}}
        & \textbf{GRNTok (ours)}
        & ViT-B+$^{\diamond}$ & $260.5$M / $1{,}393.9$M
        & $16\times16$ & 64 & N/A & 150 ep.
        & 0.62 & 24.16 & 0.701 & -- \\

        \bottomrule
        \addlinespace[3pt]
    \end{tabular}}
    \vspace{-8pt}
    \begin{minipage}{\textwidth}
        \footnotesize
        $\diamond$ To keep the number of experts manageable, we add 4 layers to the decoder and 6 to the ViT-B encoder.
        $^{\ast}$ Derived from released configurations or component counts.
        $^{\dagger}$ FSQ reproduction from~\cite{DBLP:conf/nips/00010ZF0K24}.
        $^{\ddagger}$ BAR-FSQ uses a pretrained SigLIP2-so400M encoder,
        a ViT-L decoder and semantic alignment loss.
    \end{minipage}
    \vspace{-8pt}
\end{table*}

\noindent\textbf{Architecture.}
We implement likelihood-based GRNs as a multiscale convolutional hierarchy, progressively upsampling a learned, image-independent initial state across residual blocks~\cite{DBLP:conf/nips/VahdatK20,DBLP:conf/iclr/Child21}. Unlike the patch-based tokenizer, routing acts directly on individual feature-map locations at each resolution, where each decision selects a learned expert embedding that is added to the decoder state prior to a shared residual block. We emphasize that this is a lightweight routing implementation, which relies on an explicit router to make selections rather than on feature-based quantization. Convolutional routers parameterize the prior and variational posterior from the current decoder state, with the posterior additionally conditioned on image features.

\section{Experiments}

\subsection{Datasets and metrics.}
We evaluate image reconstruction and class-conditional generation on $256\times256$ ImageNet-1K~\cite{DBLP:conf/cvpr/DengDSLL009}, and ablate architectures and hyperparameters at that resolution on ImageNet-100 following~\cite{DBLP:conf/iclr/DuggalI0F25}; Table~\ref{tab:controlled_tokenization} compares controlled settings on ImageNet-1K at $128\times128$.
For reconstruction, we report rFID, LPIPS, PSNR, SSIM~\cite{DBLP:conf/cvpr/ZhangIESW18,DBLP:conf/nips/HeuselRUNH17,DBLP:journals/tip/WangBSS04}, and code utilization on validation sets; for class-conditional generation, we report gFID on 50K samples and Inception Score (IS)~\cite{DBLP:conf/nips/HeuselRUNH17,DBLP:conf/nips/SalimansGZCRCC16}.
We evaluate likelihood-based GRNs on dynamically binarized MNIST, CIFAR-10, CelebA $64\times64$~\cite{DBLP:conf/iccv/LiuLWT15}, and 5-bit CelebA-HQ $256\times256$~\cite{DBLP:conf/iclr/KarrasALL18}, reporting negative ELBO and importance-weighted (IW)~\cite{DBLP:journals/corr/BurdaGS15} bound in nats on MNIST and bits per dimension (bpd) otherwise.

\subsection{Controlled Comparisons and Scaling}
\label{sec:controlled_scaling}
\textbf{Setup.}
To isolate trajectory routing, we compare GRNTok with VQ, FSQ, LFQ, and BSQ on 128×128 ImageNet-1K at 18 bits per patch. All methods share the same encoder–decoder backbone and 6-layer MoE decoder (8 experts per layer, 1 active expert per patch). The only difference is how tokens are used: baselines quantize decoder inputs and route experts based on the decoder's intermediate hidden states, as in standard MoE layers, whereas GRNTok directly routes experts using discrete tokens. We match total and active parameter counts, training schedules, and architecture, while retaining each baseline's native quantizer and loss. We use ImageNet-100 to study how a fixed bit budget is allocated across decoder depth, then scale bit rate and decoder capacity on both datasets at $256\times256$ resolution.

\begin{table*}[t]
\centering
\begingroup
\footnotesize
\setlength{\tabcolsep}{1.5pt}
\renewcommand{\arraystretch}{1.12}
\captionsetup{
  font=footnotesize,
  labelfont=bf,
  justification=centering,
  singlelinecheck=false,
  position=top,
  skip=2pt
}

\grnAblPanel[0.28\textwidth]
{MoE placement.}{tab:abl_placement}{\begin{tabularx}{\linewidth}{lGGG}
    \toprule
    Placement
    & rFID$\downarrow$
    & LPIPS$\downarrow$
    & Usage$\uparrow$ \\
    \midrule

    \rowcolor{grnAblDefault}
    Front
    & 3.06 & 0.143 & 93.90\% \\

    Middle
    & 4.12 & 0.151 & 91.60\% \\

    Back
    & 4.45 & 0.155 & 90.20\% \\

    Uniform
    & 4.08 & 0.158 & 83.80\% \\

    \bottomrule
  \end{tabularx}}\hfill
\grnAblPanel[0.44\textwidth]
{Routing regularization.}{tab:abl_regularization}{\begin{tabularx}{\linewidth}{ccGGGGG}
    \toprule
    MI & LB
    & rFID$\downarrow$
    & LPIPS$\downarrow$
    & PSNR$\uparrow$
    & SSIM$\uparrow$
    & Usage$\uparrow$ \\
    \midrule

    \grnAblNo & \grnAblNo
    & 3.91 & 0.156 & 21.74 & 0.559 & 85.03\% \\

    \rowcolor{grnAblDefault}
    \grnAblYes & \grnAblNo
    & 3.06 & 0.143 & 22.39 & 0.582 & 93.90\% \\

    \grnAblNo & \grnAblYes
    & 3.71 & 0.149 & 22.26 & 0.577 & 91.24\% \\

    \grnAblYes & \grnAblYes
    & 3.73 & 0.151 & 21.82 & 0.563 & 90.48\% \\

    \bottomrule
  \end{tabularx}}\hfill
\grnAblPanel[0.26\textwidth]
{18-bit configurations.}{tab:abl_fixed_bits}{\begin{tabularx}{\linewidth}{ccGGG}
    \toprule
    $L$ & $K$
    & rFID$\downarrow$
    & LPIPS$\downarrow$
    & Usage$\uparrow$ \\
    \midrule

    3 & 64
    & 3.42 & 0.152 & 91.68\% \\

    \rowcolor{grnAblDefault}
    6 & 8
    & 3.06 & 0.143 & 93.90\% \\

    9 & 4
    & 3.00 & 0.145 & 94.60\% \\

    \grnAblPad{5}
    \bottomrule
  \end{tabularx}}

\par\vspace{5pt}

\grnAblPanel
{Routing-code conditioning.}{tab:abl_conditioning}{\begin{tabularx}{\linewidth}{lGGG}
    \toprule
    Mode
    & rFID$\downarrow$
    & LPIPS$\downarrow$
    & Usage$\uparrow$ \\
    \midrule

    Input
    & 3.77 & 0.161 & 67.67\% \\

    Layerwise
    & 3.69 & 0.152 & 74.24\% \\

    \rowcolor{grnAblDefault}
    Expert routing
    & 3.06 & 0.143 & 93.90\% \\

    \bottomrule
  \end{tabularx}}\hfill
\grnAblPanel
{Generation quality.}{tab:abl_generation}{\begin{tabularx}{\linewidth}{lGGG}
    \toprule
    Mode
    & rFID$\downarrow$
    & gFID$\downarrow$
    & IS$\uparrow$ \\
    \midrule

    Input
    & 3.77 & 4.30 & 56.29 \\

    Layerwise
    & 3.69 & 4.19 & 58.85 \\

    \rowcolor{grnAblDefault}
    Expert routing
    & 3.06 & 4.06 & 59.54 \\

    \bottomrule
  \end{tabularx}}\hfill
\grnAblPanel
{MI weight.}{tab:abl_mi_weight}{\begin{tabularx}{\linewidth}{cGGG}
    \toprule
    $\lambda_{\mathrm{MI}}$
    & rFID$\downarrow$
    & LPIPS$\downarrow$
    & Usage$\uparrow$ \\
    \midrule

    \rowcolor{grnAblDefault}
    0.01
    & 3.06 & 0.143 & 93.90\% \\

    0.05
    & 3.78 & 0.153 & 93.31\% \\

    0.1
    & 3.61 & 0.145 & 91.50\% \\

    \bottomrule
  \end{tabularx}}

\par\vspace{5pt}

\begin{minipage}{\textwidth}
\scriptsize
\textit{Ablation study settings.}
All tokenizers trained on ImageNet-100 at $256\times256$ resolution
and 18 bits per patch, with a target training budget of
200 epochs.
Shaded rows indicate the reference configurations.
$L$ and $K$ denote routed layers and experts per layer.
LB denotes load-balancing regularization following~\cite{DBLP:journals/jmlr/FedusZS22}.
\end{minipage}

\vspace{-10pt}
\endgroup
\end{table*}

\noindent
\textbf{Controlled comparison.}
As reported in Table~\ref{tab:controlled_tokenization}, GRNTok
achieves the strongest results across all four metrics under
matched coding and parameter budgets, improving rFID over
the best baseline (BSQ) from $1.60$ to $1.54$, with gains in
LPIPS, PSNR, and SSIM over every baseline.
Because every model executes one of the same eight experts per
patch at each of six layers, these improvements suggest that the
18 bits are used more effectively when they select the experts
than when they specify the decoder input.
The gain does not come from using more codes: GRNTok's code
utilization ($92.9\%$) is below that of FSQ, LFQ, and BSQ, each of
which it outperforms on every metric.

\begin{figure}[t]
    \centering
    \includegraphics[width=\linewidth]{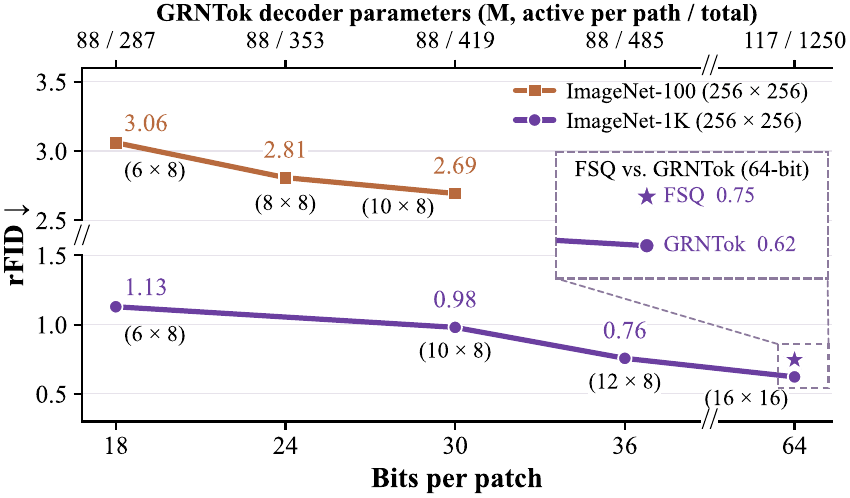}
\caption{
    \textbf{Scaling of GRNTok across coding budgets.}
    Reconstruction FID on ImageNet-100 and ImageNet-1K at
    $256\times256$ resolution.
    $(L\times K)$ denote $L$ routed layers with
    $K$ experts per layer, while the upper axis reports
    active/total decoder parameters.
    \fsqstar\ denotes the 64-bit FSQ result under controlled
    conditions.
}
    \vspace{-8pt}
    \label{fig:grntok_scale}
\end{figure}

\noindent
\textbf{Scaling.}
Distributing a fixed 18-bit code over more routed layers reduces
rFID from $3.42$ (3 layers) to $3.00$ (9 layers;
Fig.~\ref{fig:pre_exp}).
In contrast, FSQ with layerwise feature injection varies
non-monotonically, worsening from $4.31$ to $4.57$ between 3 and
6 layers.
Raising the budget by adding routed layers gives further gains:
on ImageNet-100, rFID drops from $3.06$ at 18 bits to $2.69$ at
30 bits, a trend that holds on ImageNet-1K
(Fig.~\ref{fig:grntok_scale}).
Across these runs, total decoder parameters grow from 287M to
1{,}250M while the parameters active along a trajectory grow from
88M to 117M, and a controlled 64-bit comparison with FSQ
($0.75$ vs.\ $0.62$ rFID) shows that GRNTok keeps its advantage
at higher rates.

\begin{table}[t]
    \centering
    \caption{
        \textbf{Class-conditional generation on ImageNet-1K
        at $256\times256$ resolution.} $^{\dagger}$Tokenizer trained on OpenImages.
    }
    \label{tab:main_generation}

    \small
    \setlength{\tabcolsep}{2.5pt}
    \renewcommand{\arraystretch}{1.10}

    \resizebox{\columnwidth}{!}{\begin{tabular}{@{}ll|rr|rr@{}}
        \toprule

        \rowcolor{gray!12}
        \multicolumn{2}{c|}{\textbf{Framework}}
        & \multicolumn{2}{c|}{\textbf{Generation}}
        & \multicolumn{2}{c}{\textbf{Evaluation}} \\

        \cmidrule(lr){1-2}
        \cmidrule(lr){3-4}
        \cmidrule(l){5-6}

        \rowcolor{gray!6}
        \textbf{Tokenizer}
        & \textbf{Generator}
        & \textbf{Params.}
        & \textbf{Steps}
        & \textbf{gFID}$\downarrow$
        & \textbf{IS}$\uparrow$ \\

        \midrule

        \rowcolor{gray!12}
        \multicolumn{6}{@{}l}{
            \textit{Autoregressive generation}
        } \\
        \addlinespace[2pt]

        VQGAN~\cite{DBLP:conf/cvpr/EsserRO21}
        & GPT-2
        & 1.4B & 256
        & 15.78 & 74.3 \\

        ViT-VQGAN~\cite{DBLP:conf/iclr/YuLKZPQKXBW22}
        & VIM-L
        & 1.7B & 1024
        & 4.17 & 175.1 \\

        RQ-VAE~\cite{DBLP:conf/cvpr/LeeKKCH22}
        & RQ-Trans.
        & 3.8B & 64
        & 7.55 & 134.0 \\

        VAR$^{\dagger}$~\cite{DBLP:conf/nips/TianJYPW24}
        & VAR-d16
        & 310M & 10
        & 3.30 & 274.4 \\

        LlamaGen~\cite{DBLP:journals/corr/abs-2406-06525}
        & AR-L
        & 343M & 256
        & 3.80 & 248.3 \\

        Open-MAGVIT2~\cite{DBLP:journals/corr/abs-2409-04410}
        & AR-B
        & 343M & 256
        & 3.08 & 258.3 \\

        IBQ~\cite{DBLP:conf/iccv/ShiLGYSW25}
        & AR-B
        & 342M & 256
        & 2.88 & 254.7 \\

        GigaTok-S-B~\cite{DBLP:conf/iccv/XiongLHFL25}
        & LlamaGen
        & 111M & 256
        & 3.83 & 233.3 \\

        VFMTok-L~\cite{DBLP:conf/nips/ZhengWZMWYZQ25}
        & LlamaGen
        & 343M & 256
        & 2.75 & 278.8 \\

        MergeVQ (G+R)~\cite{DBLP:conf/cvpr/LiZWT000XLW025}
        & RandAR-L
        & 343M & 64
        & 2.63 & 279.5 \\

        \midrule

        \rowcolor{gray!12}
        \multicolumn{6}{@{}l}{
            \textit{Masked token generation}
        } \\
        \addlinespace[2pt]

        VQGAN~\cite{DBLP:conf/cvpr/EsserRO21}
        & MaskGIT\cite{DBLP:conf/cvpr/ChangZJLF22}
        & 177M & 8
        & 6.18 & 182.1 \\

        TiTok-B-64~\cite{DBLP:conf/nips/YuWDSCC24}
        & MaskGIT
        & 177M & 8
        & 2.48 & 214.7 \\

        TiTok-S-128~\cite{DBLP:conf/nips/YuWDSCC24}
        & UViT-L
        & 287M & 64
        & 1.97 & 281.8 \\

        MAGVIT-v2~\cite{DBLP:conf/iclr/YuLGVSMCGGHG0ER24}
        & MLM
        & 307M & 64
        & 1.78 & 319.4 \\

        MAR~\cite{DBLP:conf/nips/LiTLDH24}
        &  MAR-B-cfg
        & 208M & 100
        & 2.31 & 281.7 \\

        MAR~\cite{DBLP:conf/nips/LiTLDH24}
        &  MAR-L-cfg
        & 479M & 100
        & 1.78 & 296.0 \\

        BiGR~\cite{DBLP:conf/iclr/HaoLQZZX0W25}
        &  BiGR-L
        & 336M & --
        & 2.71 & 275.7 \\

        \midrule

        \rowcolor{blue!6}
        \textbf{GRNTok-36bit}
        & MaskGIT
        & 270M & 116
        & 2.13 & 282.6 \\

        \rowcolor{blue!6}
        \textbf{GRNTok-36bit}
        & BAR
        & 298M & 256
        & 2.09 & 249.7 \\

        \rowcolor{blue!6}
        \textbf{GRNTok-64bit}
        & MaskGIT
        & 148M & 64
        & 2.48 & 258.7 \\

        \rowcolor{blue!6}
        \textbf{GRNTok-64bit}
        & MaskGIT
        & 270M & 64
        & 2.03 & 267.6 \\

        \bottomrule
    \end{tabular}}
    \vspace{-15pt}
\end{table}

\subsection{Image Reconstruction}
\label{sec:image_reconstruction}
We evaluate three GRNTok configurations, 18, 36, and 64 bits per patch, against representative visual tokenizers on $256\times256$ ImageNet-1K (Table~\ref{tab:main_reconstruction}). In the 18-bit regime, GRNTok attains an rFID of $1.13$, on par with MAGVIT-v2 ($1.16$) and MergeVQ ($1.12$) and behind IBQ ($1.00$) at an identical spatial resolution and coding rate. Larger coding budgets yield steady improvements, reducing rFID to $0.76$ at 36 bits and $0.62$ at 64 bits.

Considering the total per-image coding cost also adds important context to these comparisons. 18-bit GRNTok matches the rFID of 18-bit BSQ ($1.13$ vs.\ $1.14$) with only 256 spatial codes rather than 1,024, a $75\%$ smaller nominal per-image coding budget, and at a comparable budget (16,384 vs.\ 18,432 bits) 64-bit GRNTok lowers rFID to $0.62$; BSQ retains higher PSNR and SSIM in both cases. Within the GRNTok family, PSNR and SSIM peak at 36 bits, whereas rFID continues to decrease at 64 bits, where the model also changes decoder depth and expert count.

At fixed backbone depth, increasing the number of routed
blocks from six to twelve doubles the coding budget
from 18 to 36 bits per patch.
Total tokenizer parameters increase by $52.6\%$, while
the active count per spatial path remains nearly
unchanged ($178.7$M vs.\ $178.8$M).
Each newly routed block replaces a shared FFN with
eight equally sized experts, only one of which is
selected per patch at inference.
The 64-bit model additionally increases encoder and
decoder depth, bringing the active count to $260.5$M
per path. Because sparse execution decouples total model capacity from per-path computation, richer discrete representations can draw from a much larger pool of learned transformations in the decoder without a proportional rise in active parameters, at the cost of a larger stored model.

\begin{figure}[t]
    \centering
    \includegraphics[width=\linewidth]{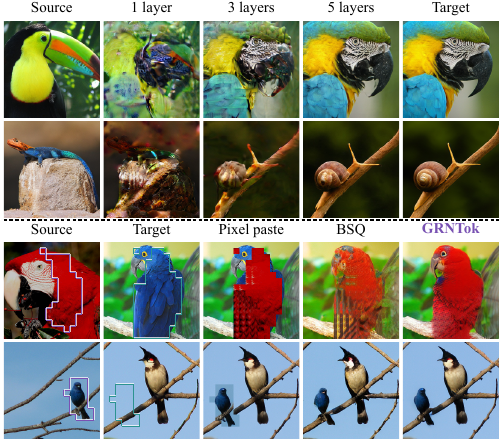}
\caption{\textbf{Qualitative image manipulation through routing.}
\textbf{Top.} Replacing source routing codes with target codes in progressively more early decoder layers shifts
the reconstruction toward the target image.
\textbf{Bottom.} Transferring codes between the outlined regions
illustrates appearance transfer and object insertion.}
    \vspace{-15pt}
    \label{fig:quali_code}
\end{figure}

\begin{figure}[t]
    \centering
    \includegraphics[width=\linewidth]{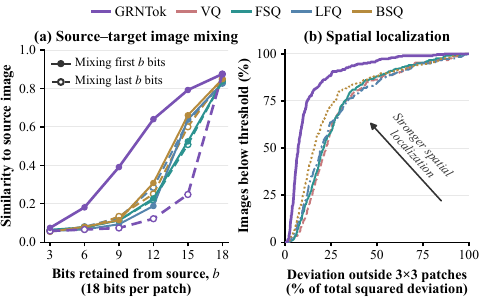}
\caption{\textbf{Code organization across depth and space.}
\textbf{(a)} DINOv2 cosine similarity to the source image when
retaining its first or last $b$ bits per patch and taking the
remaining bits from a target image.
\textbf{(b)} Cumulative distributions of the fraction of squared
deviation outside the replaced patch's $3\times3$ neighborhood,
measured relative to the unperturbed reconstruction.}
    \vspace{-15pt}
    \label{fig:code_org}
\end{figure}

\subsection{Ablation Studies}
\label{sec:ablation_studies}

\textbf{Routing-code conditioning.}
We first evaluate how the decoder uses discrete routing representations (Table~\ref{tab:abl_conditioning}). Input and Layerwise inject routing-code embeddings at the decoder input and intermediate layers, respectively, whereas Expert Routing uses the codes to select experts directly. Replacing input conditioning with routing lowers rFID from $3.77$ to $3.06$ while improving both LPIPS and code utilization. Layerwise injection improves LPIPS but leaves rFID largely unchanged. These results suggest that expert selection offers a clear advantage over embedding injection, as also evidenced by the lowest gFID and highest IS in downstream generation (Table~\ref{tab:abl_generation}).

\noindent
\textbf{Routing configuration.}
Placing the routed layers at the front of the decoder outperforms middle, back, and uniformly spaced placements in both rFID and LPIPS (Table~\ref{tab:abl_placement}).
Layers that precede the first routed layer receive no image information, which partly explains the degradation of the middle and back placements.
Under a fixed 18-bit budget, distributing routing decisions across more layers with smaller expert banks reduces rFID from $3.42$ at $(L,K)=(3,64)$ to $3.00$ at $(9,4)$ (Table~\ref{tab:abl_fixed_bits}).
We adopt $(6,8)$ as our default configuration because it achieves the lowest LPIPS at a competitive rFID

\noindent
\textbf{Routing regularization.}
Without regularization, reconstruction degrades to an rFID of $3.91$ (Table~\ref{tab:abl_regularization}).
Introducing MI regularization reduces rFID to $3.06$ and yields the strongest performance across all five reported metrics.
LB alone helps less ($3.71$), and combining it with MI hurts both reconstruction fidelity and code utilization relative to MI alone; we therefore retain the MI-only objective.
In the coefficient sweep (Table~\ref{tab:abl_mi_weight}), $\lambda_{\mathrm{MI}}=0.01$ performs best, and larger weights are worse ($3.78$ at $0.05$ and $3.61$ at $0.1$).

\subsection{Image Generation}
\label{sec:image_generation}

\noindent\textbf{Setup.}
We train class-conditional MaskGIT and adapted BAR priors~\cite{DBLP:conf/cvpr/ChangZJLF22,DBLP:journals/corr/abs-2602-09024}
on frozen GRNTok trajectories, covering masked and
autoregressive generation on $256\times256$ ImageNet-1K.
Following the token-factorization principle of
MAGVIT-v2~\cite{DBLP:conf/iclr/YuLGVSMCGGHG0ER24}, we equip MaskGIT with a
factorized prediction head that produces a $K$-way
categorical distribution for each of the $L$ routing
decisions at each spatial location.
Table~\ref{tab:main_generation} reports gFID and IS
over 50K generated images, with parameter counts
restricted to the generators.

\noindent\textbf{Generation quality.}
With the 36-bit representation, MaskGIT achieves
$2.13$ gFID and $282.6$ IS, yielding lower gFID than
MAR-B ($2.31$) with comparable IS under the reported
configurations.
The adapted BAR prior attains $2.09$ gFID with
$298$M parameters, compared with $2.63$ for the
$343$M MergeVQ--RandAR-L model.
For the same tokenizer, the two priors achieve similar
gFID, while MaskGIT yields higher IS, demonstrating
competitive synthesis across both generation paradigms.

The 64-bit representation achieves $2.48$ gFID with a $148$M MaskGIT prior, supporting generation with a compact model. Since generator capacities differ across configurations, their results characterize the performance of the tokenizer--prior pair, motivating joint consideration of representation quality and prior capacity. These findings support computational trajectories as an effective discrete interface for both masked and autoregressive image generation.

\subsection{Analysis of Routing Trajectories}
\label{sec:routing_analysis}

\noindent
\textbf{Depth organization.}
We analyze frozen GRNTok on ImageNet-100 at $256\times256$ resolution.
In Fig.~\ref{fig:code_org}(a), we retain the first or last $b$ source bits per patch, draw the remaining bits from a target image, and measure DINOv2~\cite{DBLP:journals/tmlr/OquabDMVSKFHMEA24} cosine similarity to the source.
For GRNTok, retaining early routing decisions yields substantially higher source similarity than retaining late ones, whereas quantization baselines exhibit little difference.
This asymmetry indicates that routing stages exert depth-dependent influence on reconstructed content.
Consistently, progressively replacing early source decisions with target decisions shifts the reconstruction toward the target (Fig.~\ref{fig:quali_code}, top).

\noindent
\textbf{Spatial localization.}
We perturb one spatial code and measure the fraction of squared deviation from the unperturbed reconstruction outside its $3\times3$ patch neighborhood.
The cumulative distributions in Fig.~\ref{fig:code_org}(b) show that GRNTok concentrates more of the perturbation response within this neighborhood than quantization baselines.
Transferring routing decisions between selected regions thus enables localized appearance transfer and object insertion (Fig.~\ref{fig:quali_code}, bottom).
Under identical patch correspondences, routing transfer yields more coherent object appearance and better scene integration than pixel pasting or feature-code replacement.

\begin{table}[t]
    \centering
    \caption{
        \textbf{Likelihood-based image generation.}
        Results are reported in nats on dynamically binarized MNIST
        and bpd otherwise; CelebA-HQ uses 5-bit images.
        $^{\dagger}$ denotes importance-weighted (IW) evaluation.
        VDM uses no data augmentation.
        \textcolor{blue!65!black}{\textbf{Blue}} and
        \textcolor{orange!80!black}{orange}
        indicate the best and second-best results, respectively.
    }
    \label{tab:grn_likelihood}

    \begingroup
    \small
    \setlength{\tabcolsep}{3pt}
    \renewcommand{\arraystretch}{1.12}

    \resizebox{\columnwidth}{!}{\begin{tabular}{@{}lcccc@{}}
        \toprule

        \rowcolor{gray!12}
        \textbf{Method}
        & \makecell[c]{\textbf{MNIST} \\ $28\times28$}
        & \makecell[c]{\textbf{CIFAR-10} \\ $32\times32$}
        & \makecell[c]{\textbf{CelebA} \\ $64\times64$}
        & \makecell[c]{\textbf{CelebA-HQ} \\ $256\times256$} \\

        \midrule

        \rowcolor{gray!12}
        \multicolumn{5}{@{}l}{\textit{Autoregressive, flow, and diffusion models}
        } \\
        \addlinespace[2pt]

        Sparse Transformer~\cite{DBLP:journals/corr/abs-1904-10509}
        & -- & 2.80 & -- & -- \\

        Glow~\cite{DBLP:conf/nips/KingmaD18}
        & -- & 3.35 & -- & 1.03 \\

        MaCow~\cite{DBLP:conf/nips/MaKZH19}
        & -- & 3.16 & --
        & \textcolor{orange!80!black}{0.67} \\

        DenseFlow~\cite{DBLP:conf/nips/GrcicGS21}
        & -- & 2.98 & 1.99 & -- \\

        UDM (RVE+ST)~\cite{DBLP:journals/corr/abs-2106-05527}
        & -- & 3.04 & 1.93 & -- \\

        VDM~\cite{DBLP:conf/nips/KingmaSPH21}
        & -- & \textcolor{blue!65!black}{\textbf{2.65}}
        & -- & -- \\

        \midrule

        \rowcolor{gray!12}
        \multicolumn{5}{@{}l}{\textit{Continuous-latent variational autoencoders}
        } \\
        \addlinespace[2pt]

        MAE$^{\dagger}$~\cite{DBLP:conf/iclr/MaZH19}
        & 77.98 & 2.95 & -- & -- \\

        BIVA$^{\dagger}$~\cite{DBLP:conf/nips/MaaloeFLW19}
        & 78.41 & 3.08 & 2.48 & -- \\

        NVAE$^{\dagger}$~\cite{DBLP:conf/nips/VahdatK20}
        & 78.01 & 2.91 & 2.03 & 0.70 \\

        VDVAE~\cite{DBLP:conf/iclr/Child21}
        & -- & 2.87 & -- & -- \\

        LSGM~\cite{DBLP:conf/nips/VahdatKK21}
        & 78.47 & 2.87 & -- & 0.70 \\

        Efficient-VDVAE~\cite{DBLP:journals/corr/abs-2203-13751}
        & 79.09 & 2.87
        & \textcolor{orange!80!black}{1.83}
        & \textcolor{blue!65!black}{\textbf{0.51}} \\

        Attentive VAE$^{\dagger}$~\cite{DBLP:conf/iclr/ApostolopoulouC22}
        & 77.63
        & \textcolor{orange!80!black}{2.79}
        & -- & -- \\

        Ensemble NVAE$^{\dagger}$~\cite{DBLP:conf/aistats/KvimanMKEL22}
        & 77.77 & -- & -- & -- \\

        MISVAE$^{\dagger}$~\cite{DBLP:conf/icml/HottiKMEL24}
        & \textcolor{blue!65!black}{\textbf{74.07}}
        & 3.19 & -- & -- \\

        \midrule

        \rowcolor{gray!12}
        \multicolumn{5}{@{}l}{\textit{Discrete or hybrid-latent variational autoencoders}
        } \\
        \addlinespace[2pt]

        DVAE++ (hybrid)$^{\dagger}$~\cite{DBLP:conf/icml/VahdatMBKA18}
        & 78.49 & 3.38 & -- & -- \\

        DVAE++ (discrete)$^{\dagger}$~\cite{DBLP:conf/icml/VahdatMBKA18}
        & 79.55 & 3.59 & -- & -- \\

        PixelVAE++$^{\dagger}$~\cite{DBLP:journals/corr/abs-1908-09948}
        & 78.00 & 2.90 & -- & -- \\

        \rowcolor{blue!6}
        \textbf{GRN} (NELBO)
        & 79.27 & 2.82
        & \textcolor{orange!80!black}{1.83}
        & 0.69 \\

        \rowcolor{blue!6}
        \textbf{GRN} (IW)$^{\dagger}$
        & \textcolor{orange!80!black}{77.56}
        & \textcolor{orange!80!black}{2.79}
        & \textcolor{blue!65!black}{\textbf{1.82}}
        & 0.69 \\

        \bottomrule
    \end{tabular}}

    \vspace{-8pt}
    \endgroup
\end{table}

\subsection{Density Estimation}
\label{sec:likelihood_generation}
Table~\ref{tab:grn_likelihood} tests whether discrete trajectories suffice as the latent variables of a density model trained with the ELBO alone.
Under importance-weighted\cite{DBLP:journals/corr/BurdaGS15} evaluation, GRNs surpass discrete and hybrid-latent VAEs on MNIST and CIFAR-10, and remain competitive with autoregressive, flow, and diffusion baselines on CIFAR-10.
Without importance weighting, they reach $2.82$ bpd on CIFAR-10, against $2.87$ for VDVAE and Efficient-VDVAE, and match Efficient-VDVAE at $1.83$ bpd on CelebA-64; on 5-bit CelebA-HQ they trail Efficient-VDVAE ($0.69$ vs.\ $0.51$).
These results demonstrate that our discrete variational models with computational trajectories can match strong continuous-latent VAEs across multiple benchmarks.

\section{Conclusion}
We introduced Generative Routing Networks (GRNs), which represent images through the discrete sequence of transformations executed during reconstruction. This formulation supports both visual tokenization for downstream generation (GRNTok) and end-to-end variational modeling. Controlled comparisons and scaling studies show that the framework uses coding budgets and decoder capacity effectively, yielding strong reconstruction and competitive generation performance. When formulated under a likelihood objective, GRN also serves as an effective density estimator, demonstrating promising empirical performance across multiple datasets. These results indicate that both visual reconstruction and generation benefit from the joint design of discrete representations and decoder computation.

\clearpage
\appendix
\maketitlesupplementary

\section{A Routing Perspective on Quantization}
\label{app:routing_analysis}

\subsection{Quantization as Discrete Assignment}
\label{app:routing_formulation}

We examine quantization rules under a common input-only
interface.
The suffix \textit{-quant} identifies the discrete assignment
rule, independently of the original tokenizer architecture
and training recipe.
Given encoder features $\mathbf{z}$, each group selects
an index and contributes an embedding to the decoder input,
\begin{equation}
\hat{\tau}_g
=
\operatorname*{arg\,max}_k s_{g,k}(\mathbf{z}),
\qquad
\mathbf{y}
=
\mathbf{c}
+
\sum_{g=1}^{G}\mathbf{e}_{g,\hat{\tau}_g},
\label{eq:app_common_readout}
\end{equation}
where $\mathbf{c}$ denotes positional embeddings.
VQ-quant uses the readout vectors themselves for
nearest-neighbor assignment.
The scalar and binary rules instead map their discrete
indices to the common learned embedding tables.

Table~\ref{tab:app_assignment_scores} expresses these
rules through candidate scores.
Here, $u_j$ is a bounded scalar projection before rounding,
$c_{j,k}$ is an allowed level in the same coordinates,
$\mathbf{t}$ denotes projected binary features, and
$\mathbf{v}=\mathbf{t}/\|\mathbf{t}\|_2$ for
$\mathbf{t}\neq\mathbf{0}$.
The distance-based equivalence follows from
$-\|\mathbf{z}-\mathbf{e}_k\|_2^2
=2\mathbf{e}_k^\top\mathbf{z}
-\|\mathbf{e}_k\|_2^2-\|\mathbf{z}\|_2^2$,
with scalar and binary selection obtained by substitution.
Consistent tie-breaking preserves the corresponding
hard assignments.
Packing three binary coordinates into an eight-way
index preserves their discrete information, with the
group score given by the sum of the coordinate scores. Router-quant applies GRNTok's categorical selection
to this same readout.
Its score parameters are learned separately from the
readout embeddings, allowing assignment boundaries
to adapt beyond the prescribed quantization geometry.

\subsection{Reconstruction Alignment and Learning}
\label{app:routing_properties}

\begin{proposition}[Single-group reconstruction alignment]
\label{prop:single_group_alignment}
Consider a single categorical group with fixed features $\mathbf{z}$, fixed embeddings $\{\mathbf{e}_k\}$, and a linear decoder $A$. For targets $\mathbf{x} = A\mathbf{z}$, assume $\mathbb{E}[\|\mathbf{z}\|_2^2] < \infty$, and let $M = A^\top A$. Then an \emph{affine router} can implement the score function
\begin{equation}
s_k^*(\mathbf{z})
=
2\mathbf{e}_k^\top M\mathbf{z}
-
\mathbf{e}_k^\top M\mathbf{e}_k,
\label{eq:app_aligned_score}
\end{equation}
achieving the optimal expected reconstruction error
\begin{equation}
\mathcal{R}_{\mathrm{router}}^*
=
\mathbb{E}_{\mathbf{z}}
\left[
\min_k \|A\mathbf{z} - A\mathbf{e}_k\|_2^2
\right]
\leq
\mathcal{R}_{\mathrm{NN}},
\label{eq:app_alignment_risk}
\end{equation}
where $\mathcal{R}_{\mathrm{NN}}$ denotes the expected reconstruction error under \emph{Euclidean nearest-neighbor assignment}. Moreover, the inequality is strict whenever Euclidean nearest-neighbor assignment incurs a strictly larger reconstruction error on a set of positive probability.
\end{proposition}

\begin{proof}
Expanding the squared reconstruction error gives
$\|A\mathbf{z} - A\mathbf{e}_k\|_2^2 = \mathbf{z}^\top M\mathbf{z} - s_k^*(\mathbf{z})$.
Since the quadratic term $\mathbf{z}^\top M\mathbf{z}$ is independent of $k$, maximizing $s_k^*(\mathbf{z})$ over $k$ is equivalent to minimizing $\|A\mathbf{z} - A\mathbf{e}_k\|_2^2$. Taking expectations over $\mathbf{z}$ immediately yields~\eqref{eq:app_alignment_risk}, with strictness following whenever the two assignments disagree in reconstruction error on a set of nonzero measure.
\end{proof}

\begin{table}[t]
    \centering
    \caption{
        \textbf{Quantization rules as discrete-assignment scores.}
        Group indices and candidate-independent terms are omitted.
    }
    \label{tab:app_assignment_scores}

    \small
    \setlength{\tabcolsep}{3pt}
    \renewcommand{\arraystretch}{1.16}

    \resizebox{\columnwidth}{!}{\begin{tabular}{@{}llll@{}}
        \toprule
        \rowcolor{gray!12}
        \textbf{Rule}
        & \textbf{Candidate}
        & \textbf{Score}
        & \textbf{Structure} \\
        \midrule

        VQ-quant~\cite{DBLP:conf/nips/OordVK17}
        & $\mathbf{e}_k$
        & $2\mathbf{e}_k^\top\mathbf{z}
           -\|\mathbf{e}_k\|_2^2$
        & \makecell[l]{Codebook-based\\distance} \\

        FSQ-quant~\cite{DBLP:conf/iclr/MentzerMAT24}
        & $c_{j,k}$
        & $2c_{j,k}u_j-c_{j,k}^{\,2}$
        & \makecell[l]{Fixed scalar levels} \\

        LFQ-quant~\cite{DBLP:conf/iclr/YuLGVSMCGGHG0ER24}
        & $r=\pm1$
        & $2rt_j$
        & \makecell[l]{Binary thresholds} \\

        BSQ-quant~\cite{DBLP:conf/iclr/0006XK25}
        & $r/\sqrt{d}$
        & $2rv_j/\sqrt{d}$
        & \makecell[l]{Unit-norm\\binary code} \\

        \midrule
        \textbf{Router-quant}
        & $k$
        & $[W\mathbf{z}+\boldsymbol{\beta}]_k$
        & \makecell[l]{Learned affine scores} \\

        \bottomrule
    \end{tabular}}
    \vspace{-15pt}
\end{table}

\begin{remark}[Scope and multi-group interactions]
Proposition~\ref{prop:single_group_alignment} establishes the capacity of learned routing scores to compensate for a mismatch between \emph{feature-space distance} and \emph{reconstruction error}, and a learned distance metric can provide the same alignment as well.
Note that this guarantee applies only to a single group with fixed features and embeddings, while additive multi-group readouts generally introduce cross-group interactions that preclude an \emph{independent-head optimality} guarantee.
\end{remark}

\begin{proposition}[Straight-through assignment gradients]
\label{prop:assignment_gradients}
For a single group, let $\mathbf{p} = \operatorname{softmax}(\mathbf{s}/T)$ with temperature $T > 0$, and define the straight-through weights
$\mathbf{w} = \operatorname{sg}\!\left(\operatorname{onehot}(\hat{\tau}) - \mathbf{p}\right) + \mathbf{p}$,
where $\operatorname{sg}(\cdot)$ denotes the \emph{stop-gradient} operator. Let $\mathbf{y} = \sum_k w_k \mathbf{e}_k$ be the resulting \emph{straight-through readout} (which is hard in the forward pass), $\mathbf{g} = \partial\mathcal{L}/\partial\mathbf{y}$ be the loss gradient evaluated at this hard readout, and $\bar{\mathbf{e}} = \sum_j p_j \mathbf{e}_j$ be the expected embedding under $\mathbf{p}$. Then the \emph{surrogate gradients} satisfy
\begin{equation}
\begin{aligned}
\left.
\frac{\partial\mathcal{L}}{\partial\mathbf{e}_k}
\right|_{\mathrm{readout}}
&=
\mathbf{1}_{\{k=\hat{\tau}\}}\,\mathbf{g},
\\
\frac{\partial\mathcal{L}}{\partial s_k}
&=
\frac{p_k}{T}\,
\mathbf{g}^{\top}
(\mathbf{e}_k - \bar{\mathbf{e}}).
\end{aligned}
\label{eq:app_assignment_gradients}
\end{equation}
\end{proposition}

\begin{remark}[Gradient flow interpretation]
Equation~\eqref{eq:app_assignment_gradients} follows directly from the specified straight-through computation graph~\cite{DBLP:journals/corr/BengioLC13}. Consequently, reconstruction gradients update only the selected readout embedding while informing the assignment logits through all candidate embeddings via the centered inner product $\mathbf{g}^\top(\mathbf{e}_k - \bar{\mathbf{e}})$. For VQ-quant, the codebook vectors additionally receive gradients through their role in the distance scores.
\end{remark}

\subsection{Controlled Input-Only Comparisons}
\label{app:routing_experiments}

\noindent\textbf{Configuration.}
We compare the five quantization rules on ImageNet-100
at $256\times256$ resolution with 18 bits per patch.
All models use matched encoder, projector, and decoder
architectures, with six eight-way indices per patch.
Their six $8\times768$ embedding tables are summed
at the decoder input as in
Eq.~\eqref{eq:app_common_readout}.
VQ-quant selects the nearest vector within each codebook,
FSQ-quant uses six eight-level scalars,
and LFQ-quant and BSQ-quant pack 18 binary decisions
into six groups.
BSQ-quant retains normalization across all 18 channels.
Router-quant predicts six categorical distributions.
Decoder experts retain the same internal routing mechanism
across all configurations.

\begin{table}[t]
    \centering
    \caption{
 \textbf{Quantization rules and routing configurations
    on ImageNet-100 at $256\times256$ resolution.}
    All configurations use 18 bits per patch and matched
    backbones.
    Quantization rules share an input-only embedding readout,
    while additional rows examine MI regularization,
    layerwise embedding injection, and direct expert selection.
    Usage denotes joint code utilization.
    }
    \label{tab:app_quantization_comparison}

    \small
    \setlength{\tabcolsep}{3pt}
    \renewcommand{\arraystretch}{1.14}

    \resizebox{\columnwidth}{!}{\begin{tabular}{@{}lrrrrr@{}}
        \toprule

        \rowcolor{gray!12}
        \textbf{Rule}
        & \textbf{rFID}$\downarrow$
        & \textbf{LPIPS}$\downarrow$
        & \textbf{PSNR}$\uparrow$
        & \textbf{SSIM}$\uparrow$
        & \textbf{Usage}$\uparrow$ \\

        \midrule

        VQ-quant
        & 5.24 & 0.186 & 20.05 & 0.48 & 0.26\% \\

        FSQ-quant
        & 4.46 & 0.165 & 22.06 & 0.56 & \textbf{98.35\%} \\

        LFQ-quant
        & 4.19 & 0.167 & 21.98 & 0.56 & 90.77\% \\

        BSQ-quant
        & 4.10 & 0.165 & 21.34 & 0.54 & 96.62\% \\

        \midrule

        \textbf{Router-quant}
        & 4.02 & 0.156 & 22.00 & 0.56 & 50.32\% \\

        \qquad
        \textbf{+ MI reg.}
        & 3.77 & 0.161 & 21.86 & 0.56 & 67.67\% \\

        \qquad
        \textbf{+ layerwise}
        & 3.69 & 0.152 & 22.13 & 0.57 & 74.24\% \\

        \qquad
        \textbf{+ expert}
        & \textbf{3.06} & \textbf{0.143} & \textbf{22.39} & \textbf{0.58} & 93.90\% \\

        \bottomrule
    \end{tabular}}
\end{table}

\begin{table}[t]
    \centering
    \caption{
        \textbf{FSQ-based decoder conditioning on ImageNet-100
        at $256\times256$ resolution.}
        Both variants condition six decoder layers using
        six eight-level components, totaling 18 bits per patch.
    }
    \label{tab:app_fsq_conditioning}

    \small
    \setlength{\tabcolsep}{3pt}
    \renewcommand{\arraystretch}{1.12}

    \resizebox{\columnwidth}{!}{\begin{tabular}{@{}lrrrrr@{}}
        \toprule
        \rowcolor{gray!12}
        \textbf{Configuration}
        & \textbf{rFID}$\downarrow$
        & \textbf{LPIPS}$\downarrow$
        & \textbf{PSNR}$\uparrow$
        & \textbf{SSIM}$\uparrow$
        & \textbf{Usage}$\uparrow$ \\
        \midrule

        FSQ injection
        & 4.57 & 0.162 & 21.77 & 0.55 & 98.91\% \\

        FSQ expert selection
        & 4.36 & 0.164 & 22.12 & 0.57 & 98.45\% \\

        \bottomrule
    \end{tabular}}
    \vspace{-10pt}
\end{table}

All models use 200 training epochs with matched data
processing, backbone initialization, batch sizes,
and optimization schedules.
They share reconstruction and adversarial
objectives, with assignment-specific regularizers disabled.
Hard assignments follow the respective quantization rules,
while gradients use the common straight-through interface
in Sec.~\ref{app:routing_properties}, with equal
temperature-tuning budgets.
The evaluation protocol reports rFID, LPIPS, PSNR, SSIM,
and code utilization,
selecting checkpoints by validation rFID.
This comparison isolates quantization rules within
a common reconstruction interface.

\begin{table}[t]
    \centering
    \caption{
        \textbf{Performance stability in controlled visual
        tokenization on ImageNet-1K $128\times128$.}
        All models are trained using two random seeds.
        Configurations are provided in
        Appendix~\ref{app:controlled_cost}.
    }
    \label{tab:app_controlled_stability}

    \begingroup
    \small
    \setlength{\tabcolsep}{2pt}
    \renewcommand{\arraystretch}{1.12}

    \begin{tabularx}{\linewidth}
        {@{}l*{5}{>{\centering\arraybackslash}X}@{}}
        \toprule

        \rowcolor{gray!12}
        Method
        & rFID$\downarrow$
        & LPIPS$\downarrow$
        & PSNR$\uparrow$
        & SSIM$\uparrow$
        & Usage$\uparrow$ \\

        \specialrule{0.5pt}{0pt}{0pt}
        \specialrule{0.5pt}{1pt}{0pt}

        FSQ~\cite{DBLP:conf/iclr/MentzerMAT24}
        & \makecell[c]{$1.692$\\[-1pt]
            {\scriptsize$\pm 0.027$}}
        & \makecell[c]{$0.06561$\\[-1pt]
            {\scriptsize$\pm 0.00004$}}
        & \makecell[c]{$24.28$\\[-1pt]
            {\scriptsize$\pm 0.07$}}
        & \makecell[c]{$0.7390$\\[-1pt]
            {\scriptsize$\pm 0.0017$}}
        & \makecell[c]{\textbf{99.89\%}\\[-1pt]
            {\scriptsize$\pm 0.02\%$}} \\

        \addlinespace[2pt]

        LFQ~\cite{DBLP:conf/iclr/YuLGVSMCGGHG0ER24}
        & \makecell[c]{$1.648$\\[-1pt]
            {\scriptsize$\pm 0.0113$}}
        & \makecell[c]{$0.06865$\\[-1pt]
            {\scriptsize$\pm 0.00049$}}
        & \makecell[c]{$23.79$\\[-1pt]
            {\scriptsize$\pm 0.30$}}
        & \makecell[c]{$0.7275$\\[-1pt]
            {\scriptsize$\pm 0.0106$}}
        & \makecell[c]{$94.495\%$\\[-1pt]
            {\scriptsize$\pm 1.025\%$}} \\

        \addlinespace[2pt]

        BSQ~\cite{DBLP:conf/iclr/0006XK25}
        & \makecell[c]{$1.602$\\[-1pt]
            {\scriptsize$\pm 0.0021$}}
        & \makecell[c]{$0.06610$\\[-1pt]
            {\scriptsize$\pm 0.00156$}}
        & \makecell[c]{$23.91$\\[-1pt]
            {\scriptsize$\pm 0.24$}}
        & \makecell[c]{$0.7210$\\[-1pt]
            {\scriptsize$\pm 0.0014$}}
        & \makecell[c]{$96.700\%$\\[-1pt]
            {\scriptsize$\pm 0.198\%$}} \\

        \midrule

        \textbf{GRNTok}
        & \makecell[c]{$\mathbf{1.554}$\\[-1pt]
            {\scriptsize$\pm 0.014$}}
        & \makecell[c]{$\mathbf{0.06163}$\\[-1pt]
            {\scriptsize$\pm 0.00073$}}
        & \makecell[c]{$\mathbf{24.44}$\\[-1pt]
            {\scriptsize$\pm 0.08$}}
        & \makecell[c]{$\mathbf{0.7560}$\\[-1pt]
            {\scriptsize$\pm 0.0011$}}
        & \makecell[c]{$92.02\%$\\[-1pt]
            {\scriptsize$\pm 1.26\%$}} \\

        \bottomrule
    \end{tabularx}

    \endgroup
    \vspace{-8pt}
\end{table}

\noindent\textbf{FSQ-based expert selection.}
Table~\ref{tab:app_fsq_conditioning} compares intermediate layer
injection of quantized FSQ values with direct FFN expert
selection using their bin indices.
Expert selection reduces rFID from $4.57$ to $4.36$ and
improves PSNR and SSIM, although LPIPS slightly increases.
These results suggest that using quantized codes to select
decoder transformations can improve reconstruction, but
does not uniformly improve all metrics.
Expert assignments remain determined by scalar quantization
rather than a learned categorical router. GRNTok explicitly
learns routing distributions and achieves the best rFID
of $3.06$ (Table~\ref{tab:app_quantization_comparison}).

\subsection{Results and Analysis}
\label{sec:app_quantization_results}

\noindent\textbf{Input-only assignment.}
Table~\ref{tab:app_quantization_comparison} compares
quantization rules under a common input-only embedding
readout, with approximately $193.06$--$193.09$M active
and $391.43$--$391.47$M total parameters.
Router-quant achieves an rFID of $4.02$, improving upon
the strongest alternative, BSQ-quant ($4.10$) by $1.95\%$.
This advantage emerges before using the image codes
to directly select decoder experts and is consistent
with the potential benefit identified in our theoretical
analysis of adapting categorical assignment scores
to reconstruction geometry.
With MI regularization, Router-quant further reduces
rFID to $3.77$ while increasing joint code utilization
from $50.32\%$ to $67.67\%$.
Nevertheless, higher utilization alone does not imply
better reconstruction.
Although FSQ-quant attains $98.35\%$ utilization, its
rFID remains higher, suggesting that the reconstruction
value of discrete assignments depends on more than
the fraction of available codes used.

\noindent\textbf{Routing across decoder depth.}
Extending input-only routing to multiple decoder layers,
with experts instantiated as learned embeddings, reduces
rFID to $3.69$ and improves LPIPS.
Instantiating the experts as feed-forward networks further
achieves $3.06$ rFID, together with the strongest LPIPS,
PSNR, and SSIM in the comparison.
Both configurations govern intermediate decoder computation
through discrete expert selection, using different
parameterizations of the selected modules.
These observations suggest that routing provides benefits
beyond input-level assignment by controlling reconstruction
across depth, with more expressive expert implementations
offering further improvements.

\section{Controlled Comparisons and Computational Cost}
\label{app:controlled_cost}

\subsection{Controlled Experimental Setup}
\label{app:controlled_setup}

Table~\ref{tab:controlled_tokenization} compares tokenizers
on ImageNet-1K at $128\times128$ resolution with a
$16\times16$ token grid and 18 bits per spatial location.
All variants share 12-block encoders and decoders with
hidden width 768 and FFN width 3072.
The first six decoder blocks contain eight experts each,
the remaining blocks use shared FFNs.
Backbone capacity is held fixed, and all models are trained
for 80 epochs.
For each model, all reported metrics are computed from
the checkpoint with the lowest validation rFID.

\begin{table}[t]
    \centering
    \caption{
        \textbf{Computational cost of the controlled tokenizers.}
        All variants use the shared MoE backbone.
        Timings and peak memory use batch size 64 at
        $256\times256$ resolution, whereas GFLOPs are per image.
        Training includes forward and backward computation.
    }
    \label{tab:app_tokenizer_cost}

    \small
    \setlength{\tabcolsep}{3pt}
    \renewcommand{\arraystretch}{1.12}

    \resizebox{0.80\columnwidth}{!}{\begin{tabular}{@{}lrrr@{}}
        \toprule

        \rowcolor{gray!12}
        \textbf{Method}
        & \textbf{GFLOPs}
        & \textbf{Time (ms)}
        & \textbf{Memory (GiB)} \\

        \midrule

        \multicolumn{4}{@{}l}{\textit{Training}} \\
        \addlinespace[2pt]

        VQ
        & 355.48 & 431.7 & 25.60 \\

        FSQ
        & 353.04 & 355.2 & 25.57 \\

        LFQ
        & 353.08 & 356.8 & 25.77 \\

        BSQ
        & 353.07 & 354.8 & 25.59 \\

        \rowcolor{blue!6}
        GRNTok
        & 461.65 & 400.0 & 27.00 \\

        \midrule

        \multicolumn{4}{@{}l}{
            \textit{Reconstruction inference}
        } \\
        \addlinespace[2pt]

        VQ
        & 119.40 & 198.4 & 4.70 \\

        FSQ
        & 116.98 & 122.3 & 4.73 \\

        LFQ
        & 116.98 & 124.0 & 4.82 \\

        BSQ
        & 116.98 & 123.7 & 4.74 \\

        \rowcolor{blue!6}
        GRNTok
        & 119.41 & 125.3 & 4.84 \\

        \bottomrule
    \end{tabular}}
    \vspace{-10pt}
\end{table}

VQ uses a $2^{18}$-entry codebook with 18-dimensional vectors;
FSQ uses six scalar components with eight levels each;
LFQ and BSQ use 18 binary components.
Their quantized representations are projected to the decoder
input, and experts are selected by internal routers.
GRNTok instead encodes six eight-way routing decisions per
patch and executes the corresponding experts from an
image-independent initial state.
Reconstruction, perceptual, and adversarial objectives
are shared.
Following the original works,
VQ retains codebook and commitment losses~\cite{DBLP:conf/nips/OordVK17},
LFQ combines commitment and entropy regularization~\cite{DBLP:conf/iclr/YuLGVSMCGGHG0ER24},
BSQ uses entropy regularization~\cite{DBLP:conf/iclr/0006XK25},
and FSQ requires no auxiliary quantization loss~\cite{DBLP:conf/iclr/MentzerMAT24}.
GRNTok uses mutual-information regularization across routing layers.
Table~\ref{tab:app_controlled_stability} reports mean $\pm$ standard deviation across two random seeds.
GRNTok achieves the best mean rFID, LPIPS, PSNR, and SSIM, with low run-to-run variation,
indicating robust reconstruction gains across tested initializations.

\begin{figure}[t]
    \centering
    \includegraphics[width=\columnwidth]
    {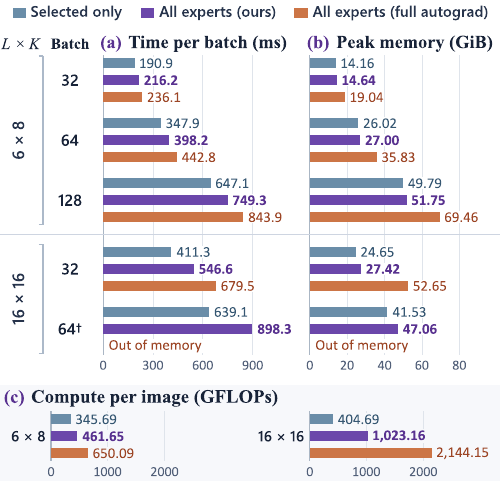}
    \caption{
        \textbf{Training cost of expert evaluation strategies.}
        $L$ and $K$ denote the number of routed layers
        and experts per layer, respectively.
        Both configurations use $256\times256$ inputs
        and a 12-block encoder.
        Decoder depth is 12 for $6\times8$ and 16 for
        $16\times16$.
        At $16\times16$ with batch size $64^{\dagger}$,
        each successful run yielded one timing window,
        and full autograd exceeded the 80\,GB memory budget.
    }
    \label{fig:app_expert_evaluation}
    \vspace{-8pt}
\end{figure}

\subsection{Training and Inference Cost}
\label{app:computational_cost}

During training, GRNTok evaluates all candidate experts
under \texttt{no\_grad} and forms a zero-valued correction
with differentiable routing weights, supplying the
all-expert straight-through routing gradient.
The selected expert is separately evaluated with autograd
to produce the hard forward reconstruction and propagate
gradients to its parameters and the preceding decoder state.
We label this implementation \emph{All experts (ours)}
in Fig.~\ref{fig:app_expert_evaluation}.
Inference evaluates only the selected expert.

\noindent\textbf{Measurement setup.}
We measure tokenizer forward--backward computation and
reconstruction inference on an A800 80GB GPU using BF16
at $256\times256$ resolution with patch size 16.
Each comparison uses the same GPU, with timings reported
as the median of three measurement windows unless noted.
GFLOPs are profiled per image.

\noindent\textbf{Tokenizer comparison.}
Relative to the mean runtime of FSQ, LFQ, and BSQ
in Table~\ref{tab:app_tokenizer_cost}, GRNTok incurs
$12.5\%$ more training time and $1.6\%$ more reconstruction
inference time.
VQ's longer runtime reflects exhaustive nearest-neighbor
search over its $2^{18}$-entry codebook.
The training overhead primarily arises from GRNTok's
all-expert routing-gradient computation, whereas the
three baselines evaluate only selected experts.

\begin{figure}[t]
    \centering
    \includegraphics[
        width=0.9\columnwidth,
    ]{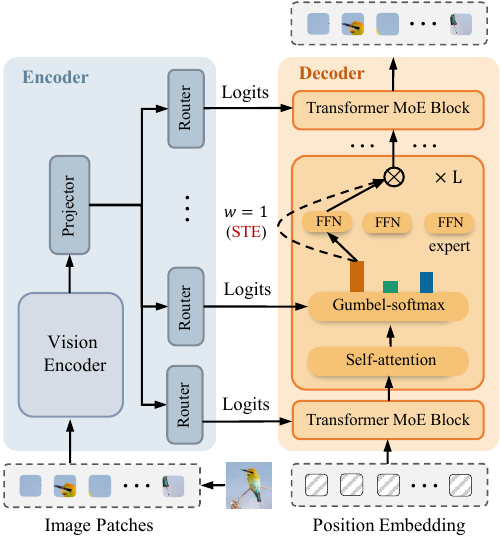}
    \caption{
        \textbf{GRNTok architecture.}
        The encoder predicts a routing trajectory for each
        spatial location. Starting from fixed positional
        embeddings, the decoder executes selected FFN experts
        interleaved with shared self-attention.
        The diagram illustrates hard forward routing.
    }
    \label{fig:app_grntok_architecture}
    \vspace{-12pt}
\end{figure}

\begin{table}[t]
    \centering
    \caption{
        \textbf{GRNTok configurations for ImageNet-1K reconstruction.}
        Parameter counts include the encoder, routing modules,
        and decoder; active parameters are counted per spatial
        routing path. Adversarial weights apply after GAN activation.
    }
    \label{tab:app_grntok_configuration}

    \begingroup
    \footnotesize
    \setlength{\tabcolsep}{2.5pt}
    \renewcommand{\arraystretch}{1.10}

    \resizebox{\columnwidth}{!}{\begin{tabular}{@{}lccc@{}}
        \toprule

        \rowcolor{gray!12}
        \textbf{Configuration}
        & \textbf{18-bit}
        & \textbf{36-bit}
        & \textbf{64-bit} \\

        \midrule

        \rowcolor{gray!6}
        \multicolumn{4}{@{}l}{\textbf{Architecture}} \\

        Image resolution
        & \multicolumn{3}{c}{$256\times256$} \\

        Patch size
        & \multicolumn{3}{c}{$16\times16$ pixels} \\

        Token grid
        & \multicolumn{3}{c}{$16\times16$} \\

        Encoder blocks
        & 12 & 12 & 18 \\

        Projector blocks
        & 1 & 1 & 3 \\

        Decoder blocks
        & 12 & 12 & 16 \\

        Routed blocks $L$
        & 6 & 12 & 16 \\

        Experts per block $K$
        & 8 & 8 & 16 \\

        Hidden dimension
        & \multicolumn{3}{c}{768} \\

        Attention heads
        & \multicolumn{3}{c}{12} \\

        FFN hidden dimension
        & \multicolumn{3}{c}{3072} \\

        Active parameters
        & 178.7M & 178.8M & 260.5M \\

        Total parameters
        & 377.1M & 575.5M & 1,393.9M \\

        Bits per image
        & 4,608 & 9,216 & 16,384 \\

        \midrule

        \rowcolor{gray!6}
        \multicolumn{4}{@{}l}{\textbf{Optimization}} \\

        Training epochs
        & \multicolumn{3}{c}{150} \\

        Global batch size
        & \multicolumn{3}{c}{624} \\

        Optimizer
        & \multicolumn{3}{c}{AdamW} \\

        Tokenizer learning rate
        & \multicolumn{3}{c}{$1\times10^{-4}$} \\

        Discriminator learning rate
        & \multicolumn{3}{c}{$1\times10^{-4}$} \\

        Tokenizer $(\beta_1,\beta_2)$
        & \multicolumn{3}{c}{$(0.9,0.95)$} \\

        Discriminator $(\beta_1,\beta_2)$
        & \multicolumn{3}{c}{$(0.5,0.95)$} \\

        Weight decay
        & \multicolumn{3}{c}{0} \\

        Warm-up epochs
        & \multicolumn{3}{c}{5} \\

        Tokenizer learning-rate schedule
        & \multicolumn{3}{c}{Cosine decay} \\

        Minimum tokenizer learning rate
        & \multicolumn{3}{c}{$5\times10^{-5}$} \\

        Cosine decay epochs
        & \multicolumn{3}{c}{54} \\

        Discriminator start epoch
        & \multicolumn{3}{c}{55} \\

        Adversarial loss start epoch
        & \multicolumn{3}{c}{58} \\

        \midrule

        \rowcolor{gray!6}
        \multicolumn{4}{@{}l}{\textbf{Training objective}} \\

        Reconstruction loss
        & \multicolumn{3}{c}{Pixelwise $\ell_1$} \\

        Perceptual loss
        & \multicolumn{3}{c}{LPIPS} \\

        Adversarial objective
        & \multicolumn{3}{c}{Hinge GAN} \\

        Reconstruction weight
        & \multicolumn{3}{c}{1} \\

        $\lambda_{\mathrm{perc}}$ / $\lambda_{\mathrm{adv}}$ / $\lambda_{\mathrm{MI}}$
        & \multicolumn{3}{c}{1 / 1 / 0.01} \\

        Gumbel--Softmax temperature
        & \multicolumn{3}{c}{1} \\

        \bottomrule
    \end{tabular}}

    \endgroup

    \vspace{-12pt}
\end{table}

\begin{figure}[t]
    \centering
    \includegraphics[width=\columnwidth]
    {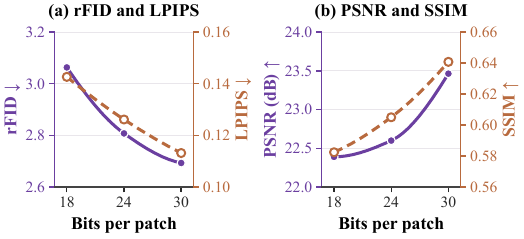}
    \caption{
        \textbf{Scaling on ImageNet-100 at $256\times256$.}
        Markers denote evaluated configurations; curves
        interpolate between them. Each panel uses separate
        vertical axes for its two metrics.
    }
    \label{fig:app_imagenet100_scaling}
    \vspace{-8pt}
\end{figure}

\noindent\textbf{All-expert evaluation.}
Figure~\ref{fig:app_expert_evaluation} compares our
implementation with selected-only evaluation and
full autograd over all experts.
Selected-only evaluation provides a cost reference
with a different routing gradient.
For $6\times8$, our implementation increases training
time by $13.3\%$--$15.8\%$ and peak memory by
$3.4\%$--$3.9\%$ over this reference
(Fig.~\ref{fig:app_expert_evaluation}(a,b)),
despite a $33.5\%$ increase in GFLOPs
(Fig.~\ref{fig:app_expert_evaluation}(c)).
At $16\times16$ (batch size 32), the respective increases
reach $32.9\%$, $11.3\%$, and $152.8\%$.
At this scale, our implementation reduces training time
by $19.6\%$ and peak memory by $47.9\%$ relative to
full autograd, demonstrating the computational benefit
of detaching candidate outputs during training.

\noindent\textbf{Architectural overhead.}
Under the same settings, replacing the six
expert banks with standard FFNs reduces total parameters
from $386.7$M to $174.0$M, decreasing training and
reconstruction time by $16.3\%$ and $13.6\%$,
respectively.

\section{GRNTok Reconstruction Configurations}
\label{app:grntok_reconstruction}

This section details the three GRNTok configurations evaluated
in Table~\ref{tab:main_reconstruction}.

\subsection{Model Architecture}
\label{app:grntok_architecture}

Figure~\ref{fig:app_grntok_architecture} illustrates the
encoder--decoder architecture, with configuration details
summarized in Table~\ref{tab:app_grntok_configuration}.
Each $256\times256$ image is partitioned into
$16\times16$-pixel patches, forming a $16\times16$ token grid.
The encoder follows the ViT-B architecture.
The shared projector contains one residual MLP block for the 18-bit and 36-bit models, and three residual MLP blocks for the 64-bit model.
Its output feeds $L$ routing heads, each implemented as
a single linear layer predicting a $K$-way categorical
distribution at every spatial location.
The decoder starts from fixed two-dimensional sinusoidal
positional embeddings.
Its first $L$ blocks combine shared self-attention with routed
FFN experts, while any remaining blocks use shared FFNs.
Each expert is an MLP with two linear layers.
A patch projection and convolutional refinement head produce
the reconstructed image.
The resulting budget is $L\log_2K$ bits per patch and
$256L\log_2K$ bits per image. The active parameters includes those from the encoder, projector, router, and active parameters  in decoder.
The parameters in Table~\ref{tab:app_grntok_configuration} exclude the router parameters of the MoE layers in the decoder.
Active counts refer to one spatial routing path.

At a fixed coding budget, our ablation favors deeper routing
with fewer experts per layer
(Table~\ref{tab:abl_fixed_bits}), motivating this allocation
to improve reconstruction while limiting the cost of
all-expert evaluation during training.
Accordingly, the 64-bit variant uses 16 routed decoder
blocks instead 12, accompanied by six additional
Transformer blocks in the encoder.
The 64-bit FSQ baseline in Fig.~\ref{fig:grntok_scale} uses the same encoder--decoder backbone as 64-bit GRNTok,
but retains standard FSQ quantization and supplies the quantized
features only at the decoder input.

\begin{table}[t]
    \centering
    \caption{
        \textbf{Generation configurations.}
        Parameter counts include the complete generative
        prior and prediction heads, excluding GRNTok.
        BAR steps count spatial autoregressive updates;
        head iterations are reported separately.
    }
    \label{tab:app_generation_configuration}
    \begingroup
    \small
    \setlength{\tabcolsep}{3pt}
    \renewcommand{\arraystretch}{1.10}
    \resizebox{\columnwidth}{!}{\begin{tabular}{@{}lccc@{}}
        \toprule
        \rowcolor{gray!12}
        \textbf{Setting}
        & \shortstack{\textbf{MaskGIT}\\36-bit}
        & \shortstack{\textbf{MaskGIT}\\64-bit}
        & \shortstack{\textbf{BAR}\\36-bit} \\
        \midrule
        \rowcolor{gray!6}
        \multicolumn{4}{@{}l}{\textbf{Architecture}} \\
        Spatial grid & \multicolumn{3}{c}{$16\times16$} \\
        Routing $(L,K)$ & $(12,8)$ & $(16,16)$ & $(12,8)$ \\
        Transformer blocks & 24 & 13 & 24 \\
        Hidden width & \multicolumn{3}{c}{768} \\
        Attention heads & \multicolumn{3}{c}{12} \\
        Masked-head MLP blocks & -- & -- & 3 \\
        Masked-head width & -- & -- & 1024 \\
        Parameters & 270.3M & 147.8M & 297.6M \\
        \midrule
        \rowcolor{gray!6}
        \multicolumn{4}{@{}l}{\textbf{Optimization}} \\
        Training epochs & 800 & 800 & 400 \\
        Global batch size & 1536 & 1896 & 2052 \\
        Optimizer & \multicolumn{3}{c}{AdamW} \\
        Peak learning rate & $10^{-4}$ & $5\times10^{-5}$ & $4\times10^{-4}$ \\
        Minimum learning rate & $10^{-6}$ & $10^{-6}$ & $10^{-5}$ \\
        $(\beta_1,\beta_2)$ & $(0.9,0.999)$ & $(0.9,0.999)$ & $(0.9,0.96)$ \\
        Weight decay & 0.02 & 0.02 & 0.03 \\
        Warm-up epochs & 5 & 5 & 100 \\
        Learning-rate schedule & \multicolumn{3}{c}{Cosine decay} \\
        Class-condition dropout & \multicolumn{3}{c}{0.1} \\
        EMA decay & 0.9999 & 0.9999 & -- \\

        \midrule
        \rowcolor{gray!6}
        \multicolumn{4}{@{}l}{\textbf{Sampling}} \\

        Steps
        & 116 & 64 & 256 \\

        Sampling stage steps
        & $31+21+64$ & $36+28$ & 256 \\

        Head iterations per position
        & N/A & N/A & 12 \\

        Mask-ratio schedule
        & \shortstack{Arccos*2; linear}
        & Arccos
        & Linear \\

        Stage boundaries (mask ratio)
        & $0.86;\ 0.30$ & 0.84 & N/A \\

        CFG scale
        & $1;\ Adapt.;\ 2$
        & $1;\ Adapt.$
        & $1\!\rightarrow\!4.5$ \\

        CFG schedule
        & Stagewise & Stagewise & Linear \\

        Spatial decoding
        & Parallel & Parallel & Raster \\
        \bottomrule
    \end{tabular}}
    \endgroup
    \vspace{-8pt}
\end{table}

\subsection{Training and Evaluation}
\label{app:grntok_training_evaluation}

We train on ImageNet-1K using random crops and horizontal
flips at $256\times256$ resolution.
The objective in Eq.~\eqref{eq:tok} combines pixelwise
$\ell_1$ reconstruction, LPIPS, adversarial learning,
and pairwise MI regularization with
$\lambda_{\mathrm{MI}}=0.01$.
Following recent tokenizer work~\cite{DBLP:conf/cvpr/Chen0LSC00R0B25,DBLP:conf/nips/ZhengWZMWYZQ25},
we adopt a discriminator with a frozen DINO backbone,
using DiffAugment, LeCAM, and consistency regularization
during adversarial training.
Routing uses straight-through Gumbel--Softmax at temperature
$T=1$, with the expert-evaluation implementation described
in Appendix~\ref{app:computational_cost}.

We center-crop all 50,000 ImageNet-1K validation images to $256\times256$ and reconstruct them using deterministic argmax routing.
Reconstruction FID compares the Inception-2048 feature distributions of the original and reconstructed images.
PSNR and SSIM measure reconstruction fidelity for each image pair.
Code utilization is the fraction of the $2^{18}$ possible 18-bit trajectories observed across validation images and spatial locations.

\subsection{Scaling Behavior}
\label{app:grntok_scaling}

On ImageNet-100 at $256\times256$, we increase routed layers
from $6$ to $8$ and $10$ within a 12-block decoder, keeping
$K=8$ experts per layer to obtain budgets of $18$, $24$,
and $30$ bits per patch.
Figure~\ref{fig:app_imagenet100_scaling} shows improvements
across all four reconstruction metrics: rFID decreases from
$3.06$ to $2.69$, while PSNR increases from $22.39$ to
$23.46$ dB, with lower LPIPS and higher SSIM.
The ImageNet-1K results in Table~\ref{tab:main_reconstruction}
and Fig.~4 exhibit a similar rFID trend, reaching $1.13$,
$0.76$, and $0.62$ at $18$, $36$, and $64$ bits per patch,
respectively, as coding budget and model capacity increase.
PSNR and SSIM nevertheless peak at $36$ bits, indicating
that improvements in distributional quality need not
translate into monotonic gains in pixel-level fidelity.

\begin{table}[t]
    \centering
    \caption{
        \textbf{Prior capacity and sampling on ImageNet-1K
        at $256\times256$ resolution.}
        We report gFID-50K and IS at matched sampling steps,
        all with classifier-free guidance.
    }
    \label{tab:app_generation_capacity_sampling}

    \begingroup
    \small
    \setlength{\tabcolsep}{3pt}
    \renewcommand{\arraystretch}{1.16}

    \resizebox{\columnwidth}{!}{\begin{tabular}{@{}lcrrrrr@{}}
        \toprule

        \rowcolor{gray!12}
        \multicolumn{3}{c}{\textbf{MaskGIT}}
        & \multicolumn{2}{c}{\textbf{Baseline sampling}}
        & \multicolumn{2}{c}{\textbf{Stagewise sampling}} \\

        \cmidrule(lr){1-3}
        \cmidrule(lr){4-5}
        \cmidrule(l){6-7}

        \rowcolor{gray!6}
        \textbf{Tokenizer}
        & \textbf{Params.}
        & \textbf{Steps}
        & \textbf{gFID}$\downarrow$
        & \textbf{IS}$\uparrow$
        & \textbf{gFID}$\downarrow$
        & \textbf{IS}$\uparrow$ \\

        \midrule

        \multirow{3}{*}{GRNTok-36bit}
        & \multirow{3}{*}{270.3M}
        & 64
        & 2.64 & 308.7
        & 2.20 & 282.5 \\

        & & 128
        & 2.31 & 283.8
        & 2.06 & 286.5 \\

        & & 256
        & 2.18 & 287.3
        & 1.99 & 285.6 \\

        \midrule

        \multirow{3}{*}{GRNTok-64bit}
        & \multirow{3}{*}{147.8M}
        & 64
        & 3.18 & 263.6
        & 2.48 & 258.7 \\

        & & 128
        & 2.94 & 248.7
        & 2.47 & 246.1 \\

        & & 256
        & 2.92 & 252.8
        & 2.51 & 245.7 \\

        \midrule

        & & 64
        & 2.53 & 280.9
        & 2.03 & 267.6 \\

        & & 128
        & 2.55 & 292.9
        & 2.02 & 255.6 \\

        \multirow{-3}{*}{GRNTok-64bit}
        & \multirow{-3}{*}{270.6M}
        & 256
        & 2.59 & 296.8
        & 1.97 & 257.5 \\

        \bottomrule
    \end{tabular}}
    \endgroup
    \vspace{-8pt}
\end{table}

\section{Class-Conditional Image Generation}
\label{app:generation}

\subsection{Generator Architectures}
\label{app:generator_architectures}

\noindent\textbf{Factorized MaskGIT.}
We adapt MaskGIT~\cite{DBLP:conf/cvpr/ChangZJLF22} to routing trajectories
using vocabulary factorization similar to MAGVIT-v2~\cite{DBLP:conf/iclr/YuLGVSMCGGHG0ER24}.
At each spatial location, embeddings of the $L$ routing
components are summed, yielding a sequence of $N=256$
spatial tokens.
A bidirectional Transformer with U-shaped skip connections
processes this sequence, conditioned on the class label
and masking progress through adaptive normalization.
Its output is partitioned into $L$ categorical heads with
$K$ classes each, predicting routing components without
constructing a $2^b$-way vocabulary.
The 36- and 64-bit variants use $(L,K)=(12,8)$ and $(16,16)$,
respectively. Configurations are listed in
Table~\ref{tab:app_generation_configuration}.

\noindent\textbf{Adapted BAR.}
Our BAR variant~\cite{DBLP:conf/cvpr/ChangZJLF22,DBLP:journals/corr/abs-2602-09024} combines spatial autoregression
with masked prediction within each routing trajectory.
Route embeddings are concatenated and projected at each
position; a causal Transformer then predicts a context
vector for the next position.
Conditioned on this context, a masked head comprising
three residual MLP blocks of width 1024 generates its
12 categorical routing decisions, each selecting among
eight experts.
The spatial context is reused throughout the head iterations.
Both generators produce a $16\times16$ grid of trajectories,
which the frozen GRNTok decoder converts into an image.

\subsection{Training and Evaluation Protocols}
\label{app:generation_protocols}

\noindent\textbf{Training.}
We freeze each tokenizer and extract deterministic routing
codes from ImageNet-1K images center-cropped to
$256\times256$.
Training budgets are 800 epochs for MaskGIT and 400 for BAR,
with optimization settings summarized in
Table~\ref{tab:app_generation_configuration}.
MaskGIT minimizes cross-entropy over masked routing
components, BAR weights masked and visible components
by $1$ and $0.1$, respectively.
For BAR model, random spatial generation orders are annealed
to raster order over epochs 200--300.

\noindent\textbf{Sampling and evaluation.}
We generate 50,000 images, with 50 samples per class,
and compute gFID against all 1,281,167 center-cropped
ImageNet-1K training images following ADM~\cite{DBLP:conf/nips/DhariwalN21}.
IS is evaluated on the same generated samples.
We have verified that, in our scenario, employing a multi-stage scheduling strategy for MaskGIT
yields better results compared to traditional scheduling schemes.
The key distinction lies in the use of different unmasking strategies across various stages,
while keeping the total step budget constant.
The sampling settings summarized in
Table~\ref{tab:app_generation_configuration}.
BAR uses 256 spatial autoregressive steps with KV caching
and 12 masked-head iterations per position.

\noindent\textbf{Prior scaling and sampling.}
To assess generation scaling, we train a 270.6M MaskGIT
for 64-bit trajectories with the same backbone and training
resources as the 270.3M 36-bit prior, comparing all three
priors at 64, 128, and 256 steps
(Table~\ref{tab:app_generation_capacity_sampling}).
Increasing the 64-bit prior from 147.8M to 270.6M
consistently reduces stagewise gFID, from $2.48$ to $2.03$
at 64 steps and from $2.51$ to $1.97$ at 256 steps.
At comparable prior capacity, 64-bit trajectories yield
lower stagewise gFID than 36-bit trajectories at all budgets,
although the margin narrows to $1.97$ versus $1.99$
at 256 steps.
Stagewise sampling lowers gFID in every comparison without
consistently improving IS, whereas increasing baseline
sampling steps alone does not guarantee gains.
Overall, the results support scaling prior capacity
alongside the routing representation, with generation
quality also depending on the sampling schedule.

\begin{table}[t]
    \centering
    \caption{
        \textbf{Likelihood-based GRN configurations.}
        $E_r/L_r$ denotes encoder blocks/routed decoder layers
        at resolution $r\times r$.
        Downsampling blocks are counted at their input resolution.
        DMoL denotes a discretized mixture of logistics;
        -- indicates an unused or inapplicable entry.
    }
    \label{tab:app_likelihood_configuration}

    \begingroup
    \small
    \setlength{\tabcolsep}{3pt}
    \renewcommand{\arraystretch}{1.12}

    \resizebox{\columnwidth}{!}{\begin{tabular}{@{}lcccc@{}}
        \toprule

        \rowcolor{gray!12}
        \textbf{Setting}
        & \textbf{MNIST}
        & \textbf{CIFAR-10}
        & \textbf{CelebA}
        & \textbf{CelebA-HQ} \\

        \midrule

        \rowcolor{gray!6}
        \multicolumn{5}{@{}l}{\textbf{Data and likelihood}} \\

        Image res.
        & $28\times28$ & $32\times32$
        & $64\times64$ & $256\times256$ \\

        Internal res.
        & $32\times32$ & $32\times32$
        & $64\times64$ & $256\times256$ \\

        Pixel precision
        & Binary & 8-bit & 8-bit & 5-bit \\

        Likelihood
        & Bernoulli & DMoL & DMoL & DMoL \\

        Mixture comp.
        & -- & 10 & 10 & 10 \\

        \midrule

        \rowcolor{gray!6}
        \multicolumn{5}{@{}l}{\textbf{Architecture}} \\

        Encoder blocks
        & 29 & 34 & 41 & 59 \\

        Routed layers
        & 72 & 66 & 88 & 59 \\

        Experts/layer
        & \multicolumn{4}{c}{$K=64$} \\

        Heads/location
        & \multicolumn{4}{c}{1} \\

        Width (coarser scales)
        & 128 & 512 & 512 & 512 \\

        Width (finest scale)
        & 128 & 512 & 512 & 128 \\

        Expert dim.
        & \multicolumn{4}{c}{Channel width at each scale} \\

        Bottleneck ratio
        & \multicolumn{4}{c}{$1/4$} \\

        Activation
        & \multicolumn{4}{c}{GELU} \\

        Parameters
        & 7.5M & 100.9M & 135.2M & 119.2M \\

        \midrule

        \rowcolor{gray!6}
        \multicolumn{5}{@{}l}{
            \textbf{Blocks by resolution: $E_r/L_r$}
        } \\

        $1\times1$
        & $2/2$ & $2/2$ & $2/2$ & $2/2$ \\

        $4\times4$
        & $4/5$ & $4/4$ & $4/4$ & $4/4$ \\

        $8\times8$
        & $9/25$ & $7/9$ & $7/9$ & $5/5$ \\

        $16\times16$
        & $9/33$ & $9/19$ & $7/19$ & $8/8$ \\

        $32\times32$
        & $5/7$ & $12/32$ & $9/32$ & $18/18$ \\

        $64\times64$
        & -- & -- & $12/22$ & $13/13$ \\

        $128\times128$
        & -- & -- & -- & $7/8$ \\

        $256\times256$
        & -- & -- & -- & $2/1$ \\

        \bottomrule
    \end{tabular}}
    \endgroup
    \vspace{-8pt}
\end{table}

\section{Likelihood-based GRNs}
\subsection{Model Architecture}
\label{app:likelihood_architecture}

Likelihood-based GRNs adopt a multiscale convolutional
hierarchy with bottleneck residual blocks following
VDVAE~\cite{DBLP:conf/iclr/Child21}.
The encoder extracts features across resolutions.
The decoder begins from a $1\times1$ state, each finer scale combines
a learned, image-independent state with the
upsampled preceding state, projecting channels
where required.

Each routed layer provides $K=64$ expert embeddings
at every feature-map location.
A convolutional prior router predicts categorical
probabilities and a shared state update and the selected
embedding is added to the updated state before a shared
residual transformation.
The posterior router additionally receives encoder
features at the corresponding resolution.
These embeddings provide a lightweight implementation
of routing: explicit routers predict discrete distributions
over embedding-conditioned transformations, without
quantizing encoder features.
Their ordered selections therefore constitute computational
trajectories, even though the experts share residual-network
parameters.
Embedding dimensions match the channel width at each scale.

Following NVAE~\cite{DBLP:conf/nips/VahdatK20},
the output head parameterizes a conditionally independent
Bernoulli likelihood for MNIST and a 10-component
discretized logistic mixture with within-pixel RGB
dependencies for color images.
MNIST inputs are padded to $32\times32$, while likelihood
is evaluated over the original $28\times28$ region.
Generation sequentially samples from the state-conditioned
routing prior, requiring neither the encoder nor a separate
generator.
Table~\ref{tab:app_likelihood_configuration}
summarizes the dataset-specific configurations.
Our architecture has fewer parameters than NVAE;
for comparison, NVAE’s parameter counts on the MNIST, CIFAR-10, CelebA-64, and CelebA-256 datasets
 are approximately 33M, 131M, 153M, and 330.8M, respectively.

\subsection{Data and Training}
\label{app:likelihood_training}

\noindent\textbf{Data preparation.}
MNIST uses all 60,000 training images with dynamic
binarization during training.
For CIFAR-10, we use standard 50,000 training
images and retain the native resolution.
CelebA follows the official data partitions and the
preprocessing of NVAE~\cite{DBLP:conf/nips/VahdatK20}:
aligned images are cropped to the rectangle
$(15,40,163,188)$ and resized to $64\times64$.
CelebA-HQ uses the 27,000/3,000 training/evaluation split
and 5-bit pixel precision.
Random horizontal flipping with probability $0.5$
is applied to RGB training images.

\begin{table}[t]
    \centering
    \caption{
        \textbf{Training configurations of likelihood-based GRNs.}
        Epochs denote configured training budgets;
        batch sizes are global.
        -- indicates no effective gradient clipping.
    }
    \label{tab:app_likelihood_training}

    \begingroup
    \footnotesize
    \setlength{\tabcolsep}{2pt}
    \renewcommand{\arraystretch}{1.12}

    \resizebox{0.9\columnwidth}{!}{\begin{tabular}{@{}lcccc@{}}
        \toprule

        \rowcolor{gray!12}
        \textbf{Setting}
        & \textbf{MNIST}
        & \textbf{CIFAR-10}
        & \textbf{CelebA}
        & \textbf{CelebA-HQ} \\

        \midrule

        Epochs
        & 300 & 600 & 170 & 200 \\

        Batch size
        & 64 & 16 & 12 & 4 \\

        \midrule

        \rowcolor{gray!6}
        \multicolumn{5}{@{}l}{\textbf{Optimization}} \\

        Optimizer
        & Adamax & Adamax & Adamax & AdamW \\

        Base LR ($10^{-3}$)
        & 1 & 1 & 1 & 0.4 \\

        $(\beta_1,\beta_2)$
        & \multicolumn{3}{c}{$(0.9,0.999)$}
        & $(0.9,0.9)$ \\

        Weight decay
        & 0 & 0 & 0 & 0.01 \\

        Grad.\ clip
        & -- & -- & -- & 200 \\

        \bottomrule
    \end{tabular}}

    \vspace{-8pt}
    \endgroup
\end{table}

\noindent\textbf{Variational training.}
We jointly optimize the encoder, routing prior, and
decoder using the negative ELBO in
Eq.~\eqref{eq:routing_elbo}, with unit KL weight throughout.
One posterior trajectory is sampled per image,
while each conditional categorical KL is computed exactly.
Straight-through gradients propagate directly through
posterior probabilities without Gumbel--Softmax relaxation.
No perceptual, adversarial, or MI objective is introduced.
For numerical stability, both prior and posterior
categorical distributions mix their softmax probabilities
with a $1\%$ uniform component, and residual updates
are bounded by $2\tanh(\Delta/2)$.

\noindent\textbf{Optimization.}
Training uses bfloat16 mixed precision, linear
learning-rate warm-up, cosine decay, and an exponential
moving average of model weights.
After warm-up, updates whose gradient norm exceeds
five times its running exponential average are skipped.
Table~\ref{tab:app_likelihood_training}
summarizes the optimization settings and configured budgets.

\subsection{Likelihood Evaluation and Coding Rate}
\label{app:likelihood_evaluation}

\noindent\textbf{Evaluation protocol.}
We use the standard MNIST and CIFAR-10 test sets and
follow NVAE~\cite{DBLP:conf/nips/VahdatK20} for the
CelebA-64 and CelebA-HQ evaluation splits.
Metrics are averaged across evaluation images and
reported in nats for MNIST and bits per dimension
(bpd) for color images, obtained by
dividing the negative log-likelihood bound by
$HWC\ln 2$.
CelebA-HQ is evaluated at 5-bit pixel precision.

\noindent\textbf{Likelihood bounds.}
Using the same checkpoint, we report both the
negative ELBO (NELBO) and an importance-weighted
(IW) estimate~\cite{DBLP:journals/corr/BurdaGS15}.
For $S$ independent posterior trajectories
$\boldsymbol{\tau}^{(s)}
\sim q_\phi(\boldsymbol{\tau}\mid\mathbf{x})$,
the latter is computed as
\begingroup
\setlength{\abovedisplayskip}{3pt}
\setlength{\belowdisplayskip}{3pt}
\begin{equation}
\widehat{\mathcal{N}}_S(\mathbf{x})
=
-\log\!\left[
\frac{1}{S}
\sum_{s=1}^{S}
\frac{
p_{\theta,\psi}
(\mathbf{x},\boldsymbol{\tau}^{(s)})
}{
q_\phi(\boldsymbol{\tau}^{(s)}\mid\mathbf{x})
}
\right].
\label{eq:app_iw_evaluation}
\end{equation}
\endgroup
Its expectation upper-bounds the true negative
log-likelihood, recovering NELBO at $S=1$ and
tightening as $S$ increases.
Following NVAE~\cite{DBLP:conf/nips/VahdatK20},
we use $S=1000$ for MNIST and CIFAR-10;
CelebA-64 and CelebA-HQ use $S=100$ and $S=32$,
respectively.
Importance weighting is restricted to evaluation,
while training retains the ELBO objective.
Table~\ref{tab:grn_likelihood} reports both NELBO
and IW estimates, with published baselines retaining
their original estimators and sampling budgets.

\noindent\textbf{Learned coding rate.}
The trajectory KL in Eq.~\eqref{eq:routing_elbo}
defines an image-dependent variational rate,
\begin{equation}
R(\mathbf{x})
=
\frac{1}{\ln 2}
D_{\mathrm{KL}}\!\left(
q_\phi(\boldsymbol{\tau}\mid\mathbf{x})
\,\middle\|\,
p_{\theta,\psi}(\boldsymbol{\tau})
\right).
\label{eq:app_variational_rate}
\end{equation}
This rate measures the variational coding cost of
the trajectory relative to its learned prior,
while the routing architecture remains fixed.
It constitutes only the latent contribution to
the likelihood objective and is distinct from
GRNTok's fixed-length token budget.

\begin{figure*}[t]
    \centering
    \includegraphics[width=1.0\textwidth]{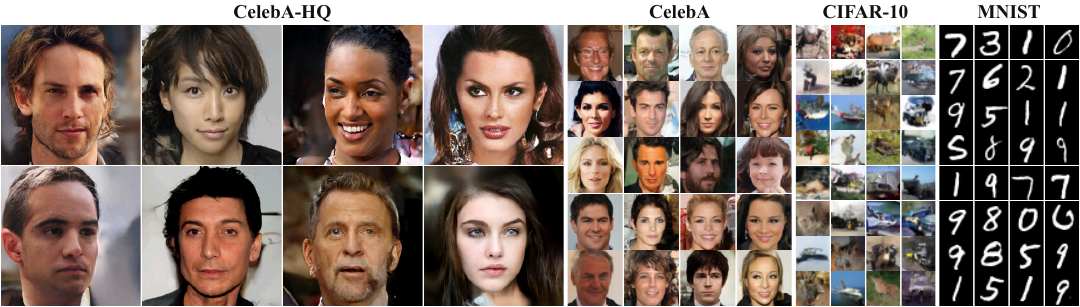}
\caption{
    \textbf{Qualitative generation with likelihood-based GRNs.}
    Prior-generated images on CelebA-HQ, CelebA, CIFAR-10,
    and MNIST.
}
\label{fig:app_likelihood_generation}
\vspace{-8pt}
\end{figure*}

\begin{figure}[t]
    \centering
    \includegraphics[width=\columnwidth]
    {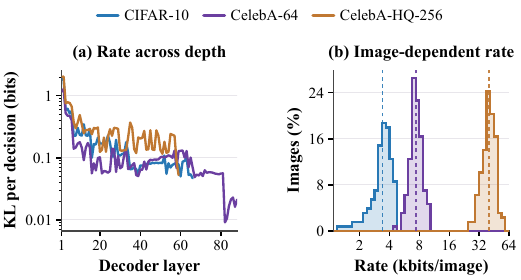}
\caption{
    \textbf{Learned rate allocation in likelihood-based GRNs.}
    (a) Mean KL per routing decision across decoder layers,
    with approximate $95\%$ confidence intervals.
    (b) Distribution of total KL rate per image;
    dashed lines indicate dataset means.
}
\label{fig:app_likelihood_rate}
    \vspace{-8pt}
\end{figure}

\noindent\textbf{Learned rate allocation.}
Figure~\ref{fig:app_likelihood_generation} illustrates
prior-driven image synthesis across four datasets and resolutions.
We further examine information allocation through the
posterior--prior KL in bits, using 128 held-out images per
dataset and four posterior trajectories per image.
Figure~\ref{fig:app_likelihood_rate}(a) shows that early
decoder layers generally incur higher KL per routing decision,
with lower values at greater depth.
The within-dataset distributions in
Fig.~\ref{fig:app_likelihood_rate}(b) reveal image-dependent
rates despite a fixed routing architecture.
Together, these observations support computational trajectories
as a generative representation with learned information
allocation across both decoder depth and input images.

\begin{table}[t]
    \centering
    \caption{
        \textbf{Routing entropy and dependence across MI weights.}
        Entropy and MI are reported in bits using deterministic
        validation codes.
        Usage denotes joint code utilization.
        Shading marks the default configuration.
    }
    \label{tab:app_mi_entropy}

    \small
    \setlength{\tabcolsep}{3pt}
    \renewcommand{\arraystretch}{1.12}

    \resizebox{0.9\columnwidth}{!}{\begin{tabular}{@{}crrrrrr@{}}
        \toprule
        \rowcolor{gray!12}
        $\lambda_{\mathrm{MI}}$
        & \textbf{rFID}$\downarrow$
        & \textbf{Usage}
        & $H_{\Sigma}$
        & $H_J$
        & $\mathrm{TC}$
        & $\overline I$ \\
        \midrule

        0
        & 3.91 & 85.03\%
        & 17.7813 & 16.7779 & 1.0034 & 0.0282 \\

        \rowcolor{blue!6}
        0.01
        & 3.06 & 93.90\%
        & 17.7493 & 17.1865 & 0.5628 & 0.0153 \\

        0.05
        & 3.78 & 93.31\%
        & 17.7344 & 17.1195 & 0.6149 & 0.0117 \\

        0.1
        & 3.61 & 91.50\%
        & 17.6679 & 17.0893 & 0.5786 & 0.0076 \\

        \bottomrule
    \end{tabular}}
    \vspace{-8pt}
\end{table}

\section{Mutual Information Regularization and Trajectory Entropy}
\label{app:mi_analysis}

\subsection{Nominal Budget and Empirical Entropy}
\label{app:mi_statistics}

The fixed-length budget
$b=\sum_{\ell=1}^{L}\log_2K_\ell$
specifies the number of bits allocated to each patch,
irrespective of the distribution of realized trajectories.
Code utilization measures the fraction of observed codes
but does not account for their relative frequencies.
We therefore examine the empirical distribution
$\widehat p$ of deterministic routing trajectories pooled
over validation images and spatial locations.

Writing $H(p)=-\sum_t p(t)\log_2p(t)$, we report
\begin{equation}
\begin{aligned}
H_{\Sigma}
&=\sum_{\ell=1}^{L}H(\widehat p_\ell),
\qquad
H_J=H(\widehat p),\\
\mathrm{TC}
&=H_{\Sigma}-H_J,\\
\overline I
&=\binom{L}{2}^{-1}
\sum_{\ell<m}
I_{\widehat p}(\tau_\ell;\tau_m),
\end{aligned}
\label{eq:app_routing_statistics}
\end{equation}
where $\widehat p_\ell$ denotes a layerwise marginal,
$\mathrm{TC}$ is total correlation, and $\overline I$
averages mutual information over layer pairs.
The gap between nominal budget and empirical joint
entropy decomposes as
\begin{equation}
b-H_J
=
\sum_{\ell=1}^{L}
\bigl[\log_2K_\ell-H(\widehat p_\ell)\bigr]
+\mathrm{TC}.
\label{eq:app_entropy_gap}
\end{equation}
Thus, uneven marginal usage and cross-layer dependence
both contribute to the entropy gap. These statistics characterize aggregate dependence among
hard routing decisions, whereas the training regularizer
in Eq.~\eqref{eq:routing_mi} uses minibatch-aggregated
soft probabilities.
Neither measures conditional MI given an individual image.
The reported entropies are finite-sample estimates of
pooled patch-code distributions, rather than measured
entropy-coded lengths.

\subsection{Effect of MI Regularization}
\label{app:mi_results}

We analyze four ImageNet-100 runs at $256\times256$
resolution with $(L,K)=(6,8)$ and no additional routing
regularizers.
Statistics are computed from saved validation histograms
covering 13,000 images and 3,328,000 patch trajectories.
All configurations allocate 18 bits per patch and share
the routing architecture and evaluation protocol.

Without MI regularization, the marginal entropy sum
already approaches the nominal budget, yet cross-layer
dependence leaves joint entropy at $16.7779$ bits
(Table~\ref{tab:app_mi_entropy}).
At $\lambda_{\mathrm{MI}}=0.01$, total correlation is
$43.9\%$ lower and joint entropy is $0.4087$ bits higher,
alongside an rFID improvement from $3.91$ to $3.06$.
Because the marginal entropy sum decreases slightly,
the higher joint entropy corresponds to reduced
cross-layer dependence rather than more uniform
individual expert usage.

Average pairwise MI decreases monotonically with its
regularization weight, whereas joint entropy and
reconstruction quality are best at $0.01$.
This distinction reflects the limited scope of pairwise
regularization: suppressing pairwise dependence does
not guarantee lower total correlation, higher joint
entropy, or better reconstruction.
Within the evaluated configurations, moderate MI
regularization provides the most favorable balance
between trajectory entropy and reconstruction fidelity.

\section{Connections to Existing Deep Generative Frameworks}
\label{app:generative_connections}

We relate GRNs to VQ-VAE, Discrete Distribution Networks
(DDN), and NVAE through their state transitions, inference
rules, and latent priors.
Table~\ref{tab:math_comparison_extended} summarizes these
connections.
The reductions below concern generative representations
and probability models; their training objectives and
gradient estimators need not coincide.
Unless stated otherwise, GRN refers to the likelihood-based
instantiation.

\subsection{A Unified State-Transition Perspective}
\label{app:connections_formulation}

Let $\mathbf{h}_\ell$ denote a deterministic decoder state
and $u_\ell$ a latent choice introduced at stage $\ell$.
A common hierarchical representation is
\begin{equation}
\begin{aligned}
\mathbf{h}_\ell
&=f^\theta_\ell(\mathbf{h}_{\ell-1},u_\ell),
\qquad \mathbf{h}_0=\mathbf{c},\\
p(\mathbf{x},\mathbf{u})
&=p_\theta(\mathbf{x}\mid\mathbf{h}_L)
\prod_{\ell=1}^{L}p(u_\ell\mid\mathbf{h}_{\ell-1}).
\end{aligned}
\label{eq:app_common_hierarchy}
\end{equation}
The state may include all features needed to summarize
preceding choices.
Here, $L$ counts latent stages, not individual neural-network
layers; a stage may contain multiple deterministic blocks.

\begin{table*}[t]
    \centering
    \caption{
        \textbf{Generative frameworks under a common
        state-transition formulation.}
        $L$ counts latent stages and cardinalities refer
        to one coding unit.
        $\delta_a$ denotes a deterministic assignment to $a$.
        The GRN column describes likelihood-based generation;
        the DDN prior refers to unconditional sampling.
    }
    \label{tab:math_comparison_extended}

    \begingroup
    \small
    \setlength{\tabcolsep}{4pt}
    \renewcommand{\arraystretch}{1.35}

    \resizebox{0.9\textwidth}{!}{\begin{tabular}{@{}lcccc@{}}
        \toprule

        \rowcolor{gray!12}
        \textbf{Aspect}
        & \textbf{GRN (ours)}
        & \textbf{DDN}~\cite{DBLP:conf/iclr/Yang25a}
        & \textbf{VQ-VAE}~~\cite{DBLP:conf/nips/OordVK17}
        & \textbf{NVAE}~\cite{DBLP:conf/nips/VahdatK20} \\

        \midrule

        Latent variable
        & $\tau_\ell\in\{1,\ldots,K_\ell\}$
        & $\tau_\ell\in\{1,\ldots,K_\ell\}$
        & $\tau\in\{1,\ldots,K\}$
        & $\mathbf{z}_\ell\in\mathbb{R}^{d_\ell}$ \\

        \rowcolor{gray!6}
        Latent stages
        & $L\geq1$
        & $L\geq1$
        & $L=1$
        & $L\geq1$ \\

        Latent-space cardinality
        & $\prod_\ell K_\ell$
        & $\prod_\ell K_\ell$
        & $K$
        & Continuous \\

        \rowcolor{gray!6}
        State update
        & $\mathcal{F}^\theta_{\ell,\tau_\ell}
           (\mathbf{h}_{\ell-1})$
        & $\mathcal{F}^{\mathrm{DDN}}_{\ell,\tau_\ell}
           (\mathbf{h}_{\ell-1})$
        & $\mathbf{e}_{\tau}$
        & $G^\theta_\ell(\mathbf{h}_{\ell-1},\mathbf{z}_\ell)$ \\

        Inference at each stage
        & $q^\ell_\phi
           (\tau_\ell\mid\mathbf{x},\mathbf{h}_{\ell-1})$
        & $\delta_{\tau^*_\ell
           (\mathbf{x},\mathbf{h}_{\ell-1})}$
        & $\delta_{\tau^*(\mathbf{x})}$
        & $q^\ell_\phi
           (\mathbf{z}_\ell\mid\mathbf{x},\mathbf{z}_{<\ell})$ \\

        \rowcolor{gray!6}
        Prior
        & $\pi^\ell_\psi
           (\tau_\ell\mid\mathbf{h}_{\ell-1})$
        & $1/K_\ell$
        & \makecell[c]{
            Uniform during tokenization;\\
            learned afterwards
          }
        & \makecell[c]{
            Conditional Gaussian\\
            $p^\ell_\theta
            (\mathbf{z}_\ell\mid\mathbf{z}_{<\ell})$
          } \\

        Training
        & ELBO
        & \makecell[c]{
            Candidate matching\\
            and Split-and-Prune
          }
        & \makecell[c]{
            Reconstruction, codebook,\\
            and commitment losses
          }
        & ELBO and regularization \\

        \bottomrule
    \end{tabular}}
    \endgroup
    \vspace{-8pt}
\end{table*}

For GRNs, $u_\ell=\tau_\ell\in\{1,\ldots,K_\ell\}$
selects a transformation
$\mathcal{F}^\theta_{\ell,\tau_\ell}$.
The resulting state-transition distribution is
\begin{equation}
P^\ell(d\mathbf{h}'\mid\mathbf{h})
=\sum_{k=1}^{K_\ell}
\pi^\ell_\psi(k\mid\mathbf{h})
\delta_{\mathcal{F}^\theta_{\ell,k}(\mathbf{h})}
(d\mathbf{h}'),
\label{eq:app_discrete_kernel}
\end{equation}
where $\delta_{\mathbf{a}}$ is a point mass at $\mathbf{a}$.
Thus, the state is continuous-valued, whereas the latent
choice determining its transition is discrete.
This formulation includes both separate expert networks
and embedding-conditioned modules of the form
$\mathcal{F}^\theta_{\ell,k}(\mathbf{h})
=R_\ell(U_\ell(\mathbf{h})+\mathbf{e}_{\ell,k})$.
In the latter, explicit categorical routing selects an
embedding that parameterizes the transition; independent
network weights for every expert are not required.

For one coding unit, the trajectory space has
$|\mathcal{T}|=\prod_\ell K_\ell$ index sequences.
With $N_\ell$ spatial decisions at stage $\ell$, this becomes
$|\mathcal{T}|=\prod_\ell K_\ell^{N_\ell}$.
Consequently, a single-stage VQ representation with $N$
positions has $K^N$ possible codes, while $L$ routing stages
at the same positions have $K^{LN}$.
These counts describe available index configurations,
not necessarily distinct reconstructions or their empirical entropy.

\subsection{VQ-VAE: A Single-Stage Constant-Module Case}
\label{app:connection_vqvae}

VQ-VAE~\cite{DBLP:conf/nips/OordVK17} assigns an encoder output
to its nearest codebook vector:
\begin{equation}
\tau^*(\mathbf{x})
=\operatorname*{arg\,min}_{k}
\|E_\phi(\mathbf{x})-\mathbf{e}_k\|_2^2,
\qquad
q(\tau\mid\mathbf{x})=\delta_{\tau^*(\mathbf{x})}(\tau).
\label{eq:app_vq_assignment}
\end{equation}
Its decoding map is recovered by setting $L=1$ and
$\mathcal{F}^\theta_{1,k}(\mathbf{h})=\mathbf{e}_k$,
followed by the original decoder.
Each candidate is therefore a constant map, independent
of the preceding state.
Nearest-neighbor assignment is also expressible as
categorical scoring,
$s_k(\mathbf{z})=2\mathbf{e}_k^\top\mathbf{z}
-\|\mathbf{e}_k\|_2^2$,
with scores constrained by the codebook geometry.

Under the uniform prior used during VQ-VAE training,
the deterministic assignment gives
\begin{equation}
D_{\mathrm{KL}}\!\left(
\delta_{\tau^*(\mathbf{x})}\,\middle\|\,
\operatorname{Unif}\{1,\ldots,K\}
\right)=\log K.
\label{eq:app_vq_constant_kl}
\end{equation}
VQ-VAE subsequently fits a prior over the learned codes.
This separates representation learning from prior learning,
as does the fixed-rate GRNTok instantiation.
Likelihood-based GRNs instead learn state-dependent
priors and posteriors jointly with reconstruction.
The reduction establishes a correspondence between
representations and decoding maps; VQ-VAE's codebook loss,
commitment loss, and straight-through update remain
distinct training choices.

\subsection{DDN: Hierarchical Candidate Selection}
\label{app:connection_ddn}

DDN~\cite{DBLP:conf/iclr/Yang25a} produces candidate images
$C_{\ell,k}(\mathbf{h}_{\ell-1})$ at each stage and
uses target-guided selection for encoding:
\begin{equation}
\tau^*_\ell
=\operatorname*{arg\,min}_{k}
\|C_{\ell,k}(\mathbf{h}_{\ell-1})-\mathbf{x}\|_2^2.
\label{eq:app_ddn_assignment}
\end{equation}
The state contains the selected image and any propagated
features.
Consequently, its encoding rule has the point-mass form
$q_{\mathrm{DDN}}(\boldsymbol{\tau}\mid\mathbf{x})
=\prod_\ell
\delta_{\tau^*_\ell(\mathbf{x},\mathbf{h}_{\ell-1})}(\tau_\ell)$.
This shares GRN's compositional indexing of state transitions,
while determining indices through candidate-image matching
rather than a learned variational encoder.

For unconditional generation, DDN samples candidate indices
with equal probability, giving
$p_{\mathrm{DDN}}(\boldsymbol{\tau})
=\prod_\ell K_\ell^{-1}$.
Split-and-Prune adjusts the candidate population to balance
matching frequencies but does not itself define this prior.
GRNs retain this branching structure while learning
state-conditioned categorical probabilities and an
observation likelihood through variational optimization.
This probabilistic extension does not equate the GRN ELBO
with DDN's intermediate matching losses and structural updates.

\noindent\textbf{Expressivity of the trajectory prior.}
Fix the transition functions and suppose that, at each stage,
distinct routing prefixes induce distinct states.
If the routers can represent arbitrary categorical
conditionals on these states, any strictly positive
distribution $\rho$ on the finite trajectory space can be
realized by choosing

\begin{equation}
\pi^\ell_\psi(k\mid
\mathbf{h}_{\ell-1}(\boldsymbol{\tau}_{<\ell}))
=\frac{\rho(\boldsymbol{\tau}_{<\ell},k)}
{\rho(\boldsymbol{\tau}_{<\ell})}.
\label{eq:app_prior_construction}
\end{equation}
Here, prefix probabilities marginalize all subsequent
choices and the empty-prefix probability is one.
Multiplying these conditionals telescopes to
$p_{\theta,\psi}(\boldsymbol{\tau})=\rho(\boldsymbol{\tau})$.
The uniform prior is therefore a special case, while learned
routers can reallocate probability across trajectories
without changing their associated transformations.

\subsection{NVAE: Continuous and Discrete Hierarchical Latents}
\label{app:connection_nvae}

NVAE~\cite{DBLP:conf/nips/VahdatK20} uses continuous latent groups
with conditional Gaussian priors,
\begin{equation}
\begin{aligned}
\mathbf{z}_\ell
&=\boldsymbol{\mu}^\ell_\theta(\mathbf{z}_{<\ell})
+\boldsymbol{\sigma}^\ell_\theta(\mathbf{z}_{<\ell})
\odot\boldsymbol{\epsilon}_\ell,\\
\boldsymbol{\epsilon}_\ell
&\sim\mathcal{N}(\mathbf{0},\mathbf{I}),
\qquad
\mathbf{h}_\ell
=G^\theta_\ell(\mathbf{h}_{\ell-1},\mathbf{z}_\ell).
\end{aligned}
\label{eq:app_nvae_transition}
\end{equation}
Its posterior factorizes as
$q_\phi(\mathbf{z}\mid\mathbf{x})
=\prod_\ell q^\ell_\phi
(\mathbf{z}_\ell\mid\mathbf{x},\mathbf{z}_{<\ell})$;
NVAE also supports flow-augmented posteriors.
Both models therefore propagate deterministic states
conditioned on sequentially sampled latent variables.
The key distinction lies in their transition distributions,
with NVAE integrating over continuous inputs,
\begin{equation}
P^\ell(d\mathbf{h}'\mid\mathbf{h})
=\int
\delta_{G^\theta_\ell(\mathbf{h},\mathbf{z})}(d\mathbf{h}')
\,p^\ell_\theta(d\mathbf{z}\mid\mathbf{h}),
\label{eq:app_continuous_kernel}
\end{equation}
whereas GRN uses the finite mixture of transformations in
Eq.~\eqref{eq:app_discrete_kernel}.
Thus, GRN provides a discrete hierarchical counterpart,
without requiring continuous decoder states to become discrete.

\noindent\textbf{Shared variational structure.}
For either latent type, let
$q_\ell=q(u_\ell\mid\mathbf{x},\mathbf{u}_{<\ell})$
and $p_\ell=p(u_\ell\mid\mathbf{u}_{<\ell})$.
The KL chain rule yields
\begin{equation}
\begin{aligned}
\mathcal{L}(\mathbf{x})
&=\mathbb{E}_{q(\mathbf{u}\mid\mathbf{x})}
[\log p_\theta(\mathbf{x}\mid\mathbf{u})]\\
&\quad-\sum_{\ell=1}^{L}
\mathbb{E}_{q(\mathbf{u}_{<\ell}\mid\mathbf{x})}
\left[D_{\mathrm{KL}}(q_\ell\|p_\ell)\right].
\end{aligned}
\label{eq:app_shared_elbo}
\end{equation}
GRNs and continuous hierarchical VAEs therefore share
the same reconstruction--rate decomposition, with
categorical and continuous latent distributions,
respectively.
Their gradient estimators differ: our likelihood-based GRN
uses a straight-through categorical surrogate rather than
Gaussian reparameterization.

This connection also clarifies the learned rate.
Writing $\bar q(\boldsymbol{\tau})
=\mathbb{E}_{p_{\mathrm{data}}(\mathbf{x})}
q_\phi(\boldsymbol{\tau}\mid\mathbf{x})$, we obtain
\begin{equation}
\begin{aligned}
&\mathbb{E}_{p_{\mathrm{data}}(\mathbf{x})}
D_{\mathrm{KL}}\!\left(
q_\phi(\boldsymbol{\tau}\mid\mathbf{x})
\,\middle\|\,p_{\theta,\psi}(\boldsymbol{\tau})
\right)\\
&\qquad=I_q(\mathbf{x};\boldsymbol{\tau})
+D_{\mathrm{KL}}\!\left(
\bar q(\boldsymbol{\tau})
\,\middle\|\,p_{\theta,\psi}(\boldsymbol{\tau})
\right).
\end{aligned}
\label{eq:app_rate_decomposition}
\end{equation}
The identity follows by inserting $\bar q$ into the
log-density ratio and averaging over the joint distribution
$p_{\mathrm{data}}(\mathbf{x})q_\phi(\boldsymbol{\tau}\mid\mathbf{x})$.
Dividing by $\ln 2$ expresses the terms in bits.
The variational rate thus accounts for both information
retained about the input and mismatch between the aggregate
posterior and the prior.
A fixed trajectory space constrains available codes,
but does not fix this rate.
GRNs consequently connect discrete representation learning
with hierarchical variational generation through learned
transformations, inference distributions, and trajectory probabilities.

\subsection{Connections to Other Discrete Representations}
\label{app:routing_connections}

Routing in our framework encompasses two design choices.
\emph{(i) Assignment} determines discrete indices through a
categorical head whose score parameters are untied from
the embeddings or transformations being selected.
This mechanism connects GRNTok to Gumbel--Softmax
quantizers~\cite{DBLP:conf/icml/RameshPGGVRCS21,DBLP:conf/iclr/JangGP17}, which learn
categorical assignments instead of prescribing a fixed
quantization rule.
\emph{(ii) Use} specifies how these indices participate in
reconstruction: they constitute the transmitted image
code and select embedding-conditioned or network-based
transformations at routed decoder layers.
Their ordered selections define a computational trajectory,
with input-only embedding selection forming a restricted
instance.
Our framework thus builds on learned discrete assignment
and extends its role to specifying decoder computation
across depth.

\section{Qualitative Results}
\label{app:qualitative_results}

\begin{figure*}[t]
    \centering
    \includegraphics[width=\textwidth]{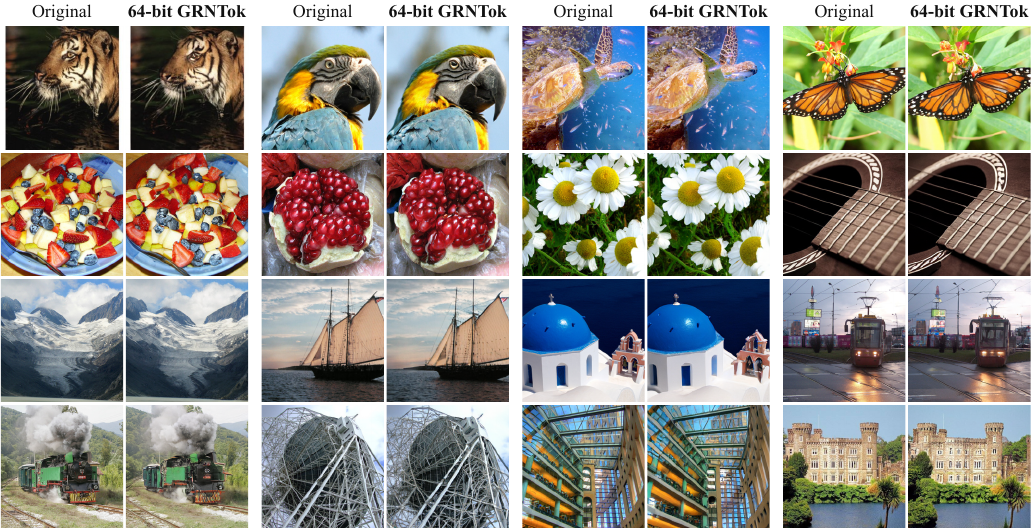}
    \caption{\textbf{64-bit GRNTok reconstructions on ImageNet-1K.} Each pair shows an original image (left) and its reconstruction (right) at $256\times256$ resolution.}
    \label{fig:app_reconstruction_group1}
\end{figure*}

\begin{figure*}[t]
    \centering
    \includegraphics[width=\textwidth]{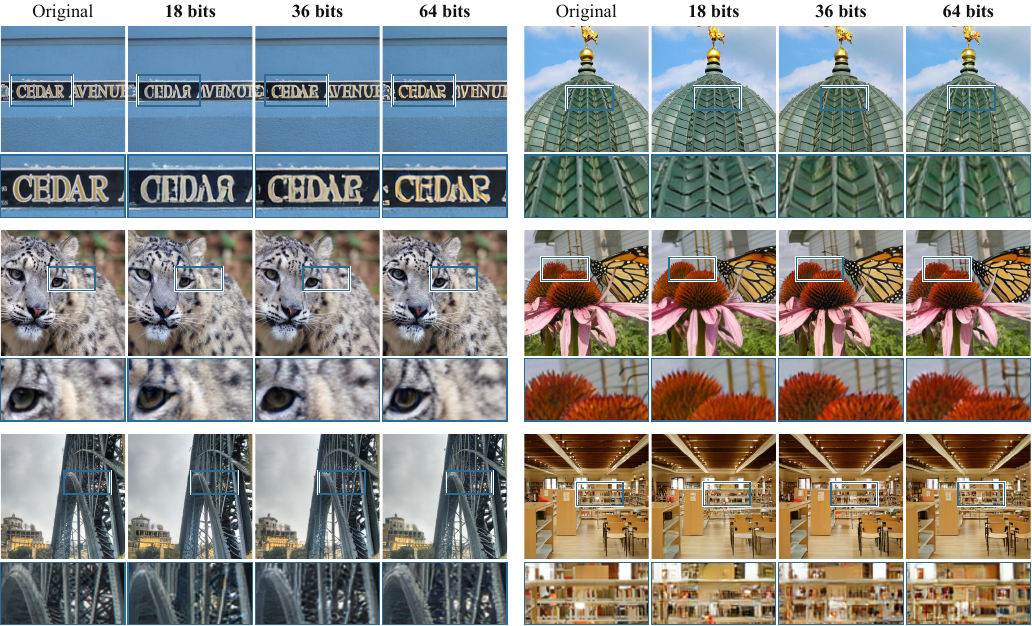}
    \caption{\textbf{Reconstruction across coding budgets.} Original images and GRNTok reconstructions at 18, 36, and 64 bits per patch; enlarged regions highlight text, texture, and structural detail.}
    \label{fig:app_reconstruction_group2}
\end{figure*}

\begin{figure*}[t]
    \centering
    \includegraphics[width=\textwidth]{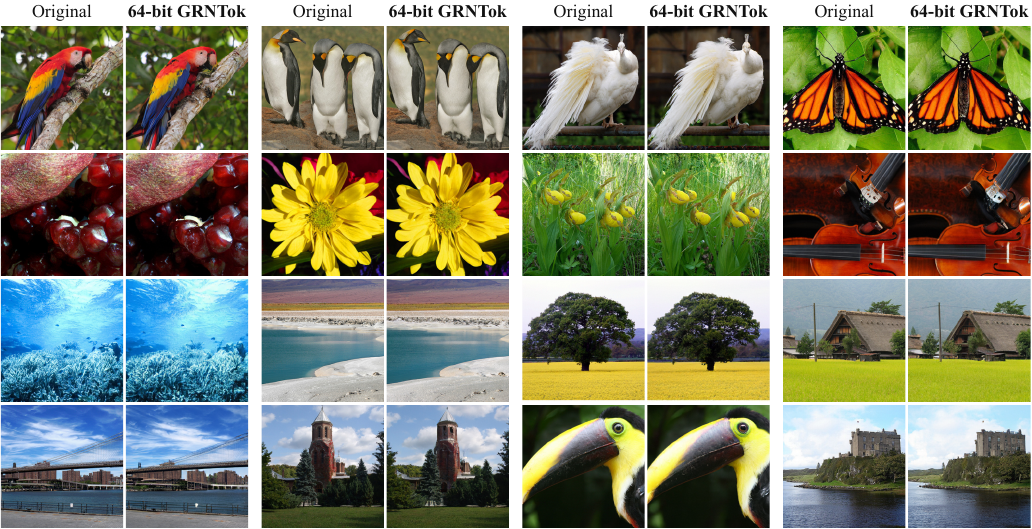}
    \caption{\textbf{Additional 64-bit GRNTok reconstructions.} Original images (left) and reconstructions (right) on ImageNet-1K at $256\times256$ resolution cover diverse objects and scenes.}
    \label{fig:app_reconstruction_group3}
\end{figure*}

\begin{figure*}[t]
    \centering
    \includegraphics[width=\textwidth]{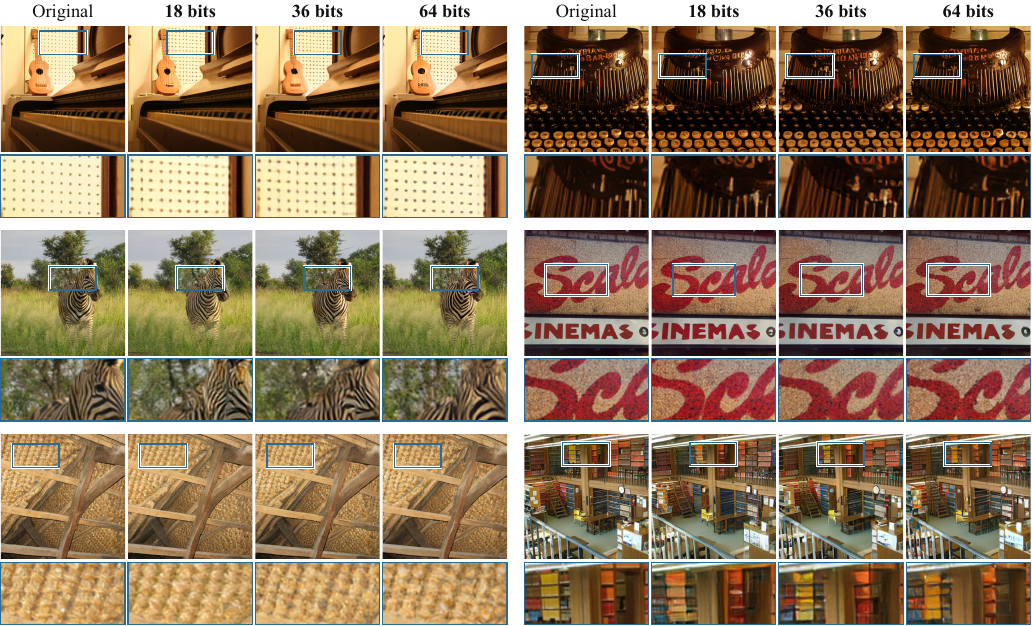}
    \caption{\textbf{Additional reconstruction comparisons across coding budgets.} GRNTok reconstructions at 18, 36, and 64 bits per patch are compared with the originals, with matched enlargements of fine details.}
    \label{fig:app_reconstruction_group4}
\end{figure*}

\begin{figure*}[t]
    \centering
    \includegraphics[width=\textwidth]{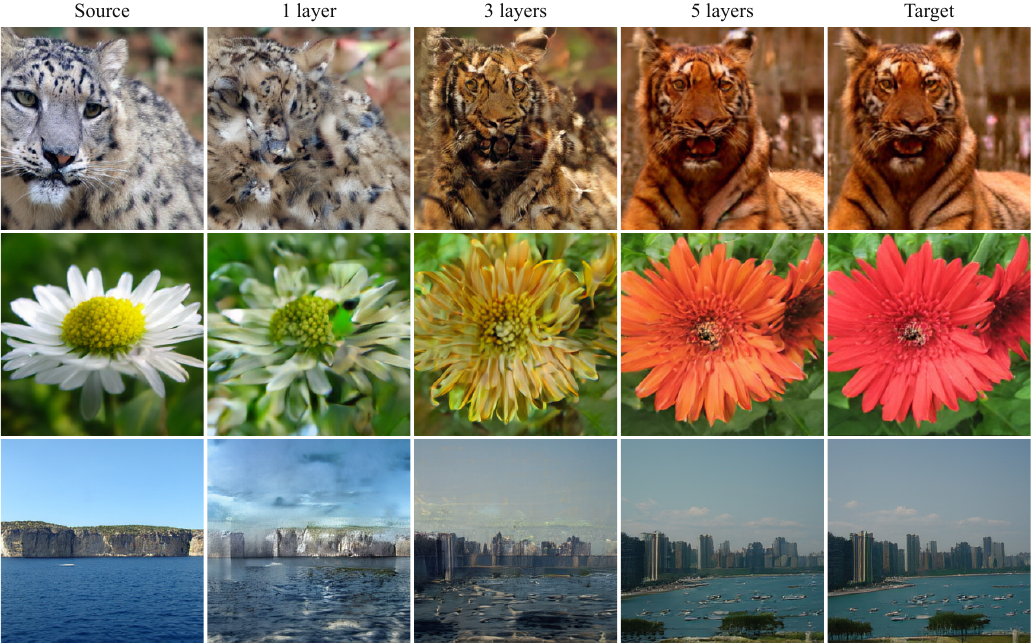}
    \caption{\textbf{Depth-wise routing replacement with 18-bit GRNTok.} Source decisions in the first 1, 3, or 5 of six routing layers are replaced by target decisions. Source and Target show endpoint reconstructions.}
    \label{fig:app_intervention_group1}
\end{figure*}

\begin{figure*}[t]
    \centering
    \includegraphics[width=\textwidth]{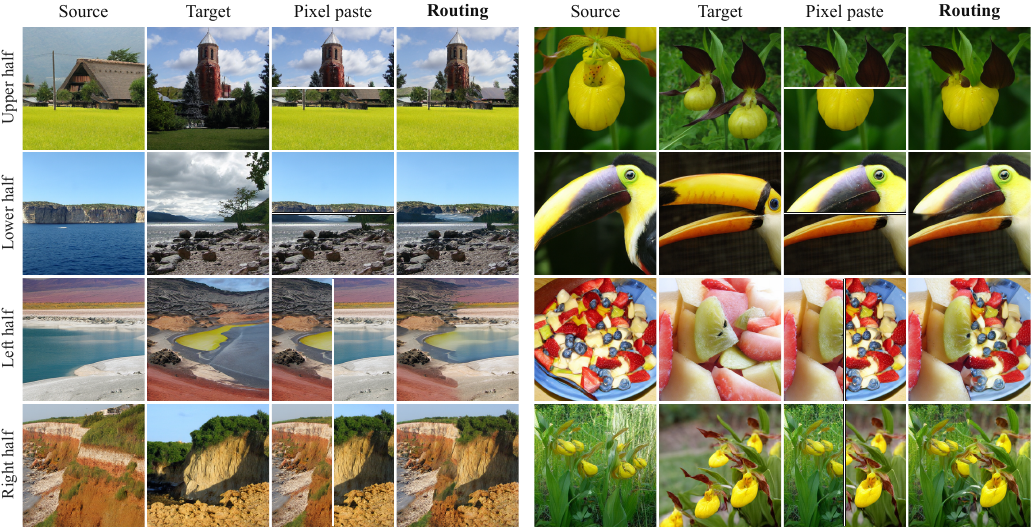}
    \caption{\textbf{Spatial routing replacement with 18-bit GRNTok.} Target routing decisions replace the indicated half of the source across all six layers. Pixel pasting uses the same reconstructed regions, with annotated dividing lines.}
    \label{fig:app_intervention_group2}
\end{figure*}

\begin{figure*}[t]
    \centering
    \includegraphics[width=\textwidth]{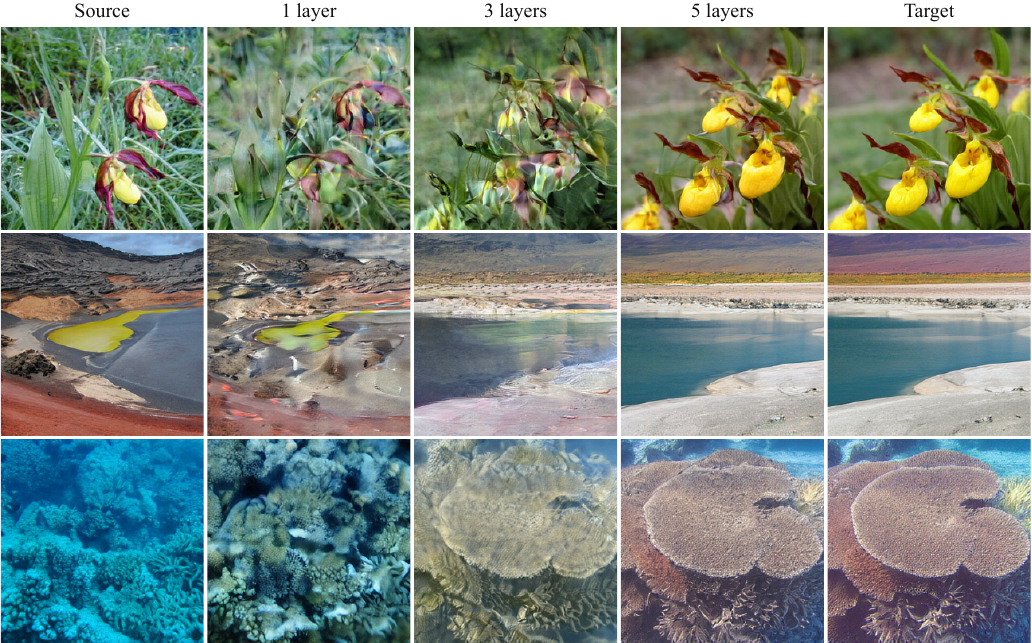}
    \caption{\textbf{Additional depth-wise routing replacements with 18-bit GRNTok.} The first 1, 3, or 5 routing layers take decisions from the target, while the remaining layers retain source decisions. Endpoints show reconstructions.}
    \label{fig:app_intervention_group3}
\end{figure*}

\begin{figure*}[t]
    \centering
    \includegraphics[width=\textwidth]{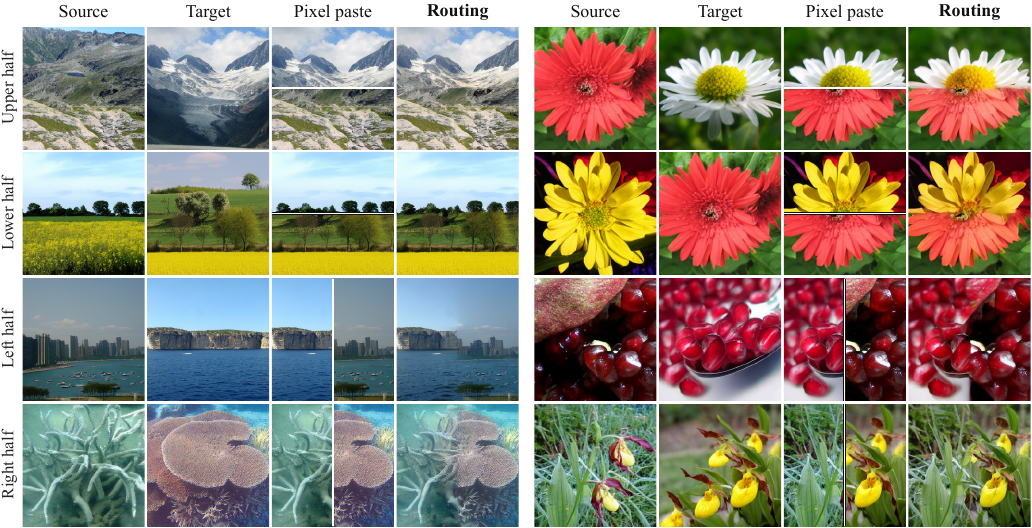}
    \caption{\textbf{Additional spatial routing replacements with 18-bit GRNTok.} Upper, lower, left, or right halves are transferred from target to source across all six routing layers. Pixel-paste controls use reconstructed images; dividing lines are annotations.}
    \label{fig:app_intervention_group4}
\end{figure*}

\begin{figure*}[p]
    \centering
    \includegraphics[width=\textwidth]{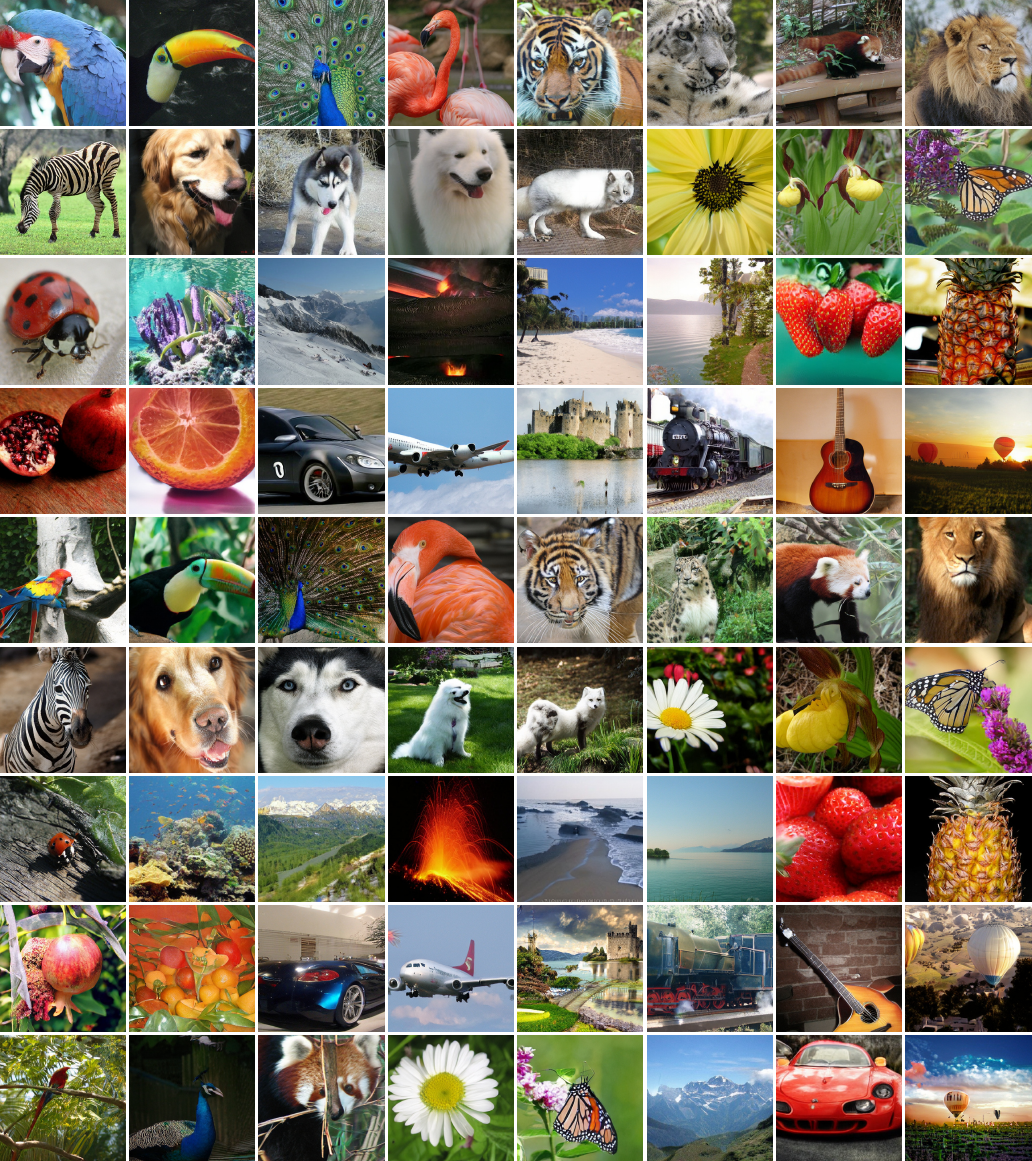}
    \caption{\textbf{Class-conditional generation with 36-bit GRNTok and BAR.} Selected $256\times256$ samples across ImageNet-1K classes.}
    \label{fig:app_generation_cropped_1}
\end{figure*}

\begin{figure*}[p]
    \centering
    \includegraphics[width=\textwidth]{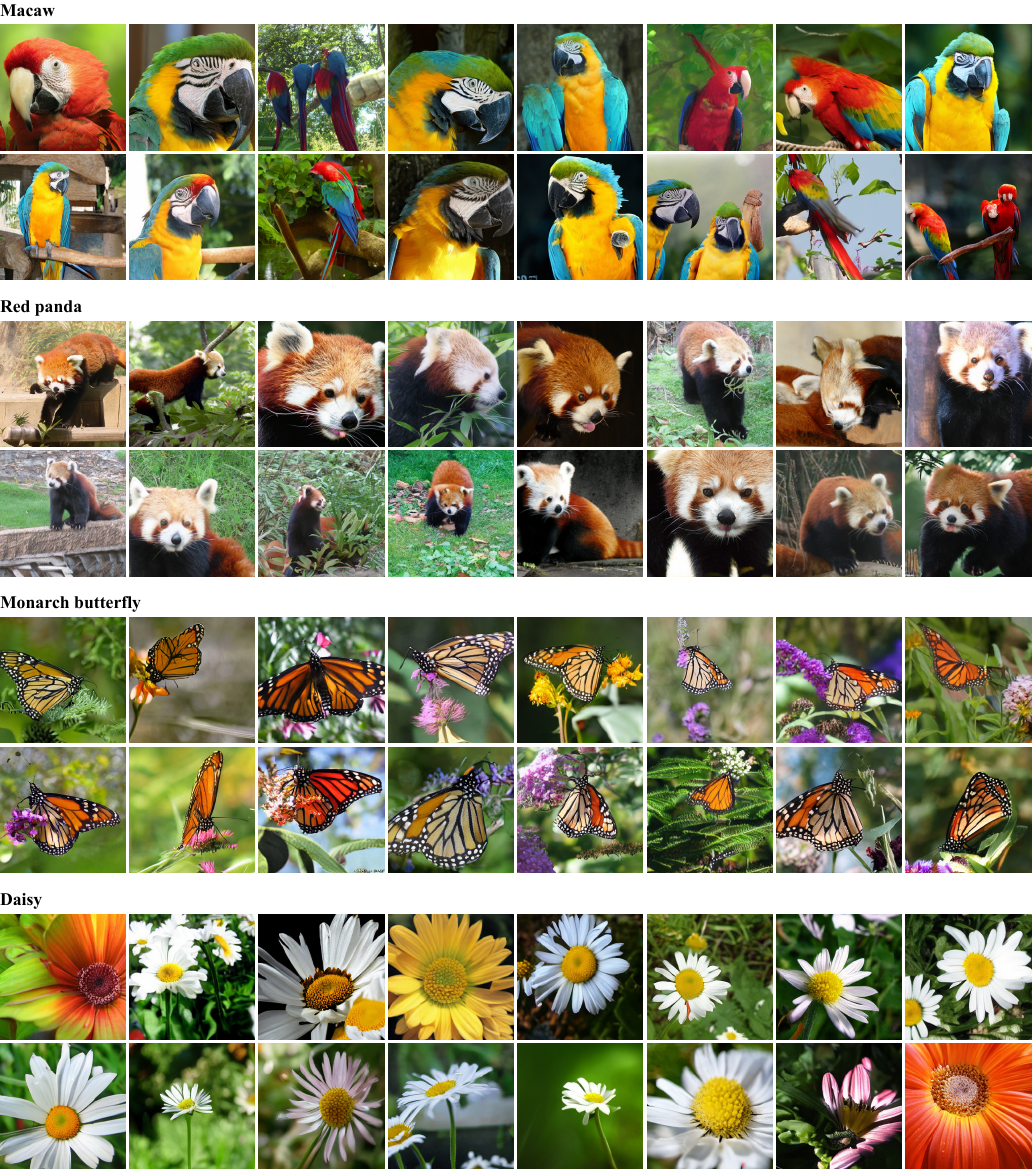}
    \caption{\textbf{Class-specific generation with GRNTok and BAR.} Selected $256\times256$ samples are grouped by ImageNet-1K class, with two rows per class.}
    \label{fig:app_generation_cropped_2}
\end{figure*}

\begin{figure*}[p]
    \centering
    \includegraphics[width=\textwidth]{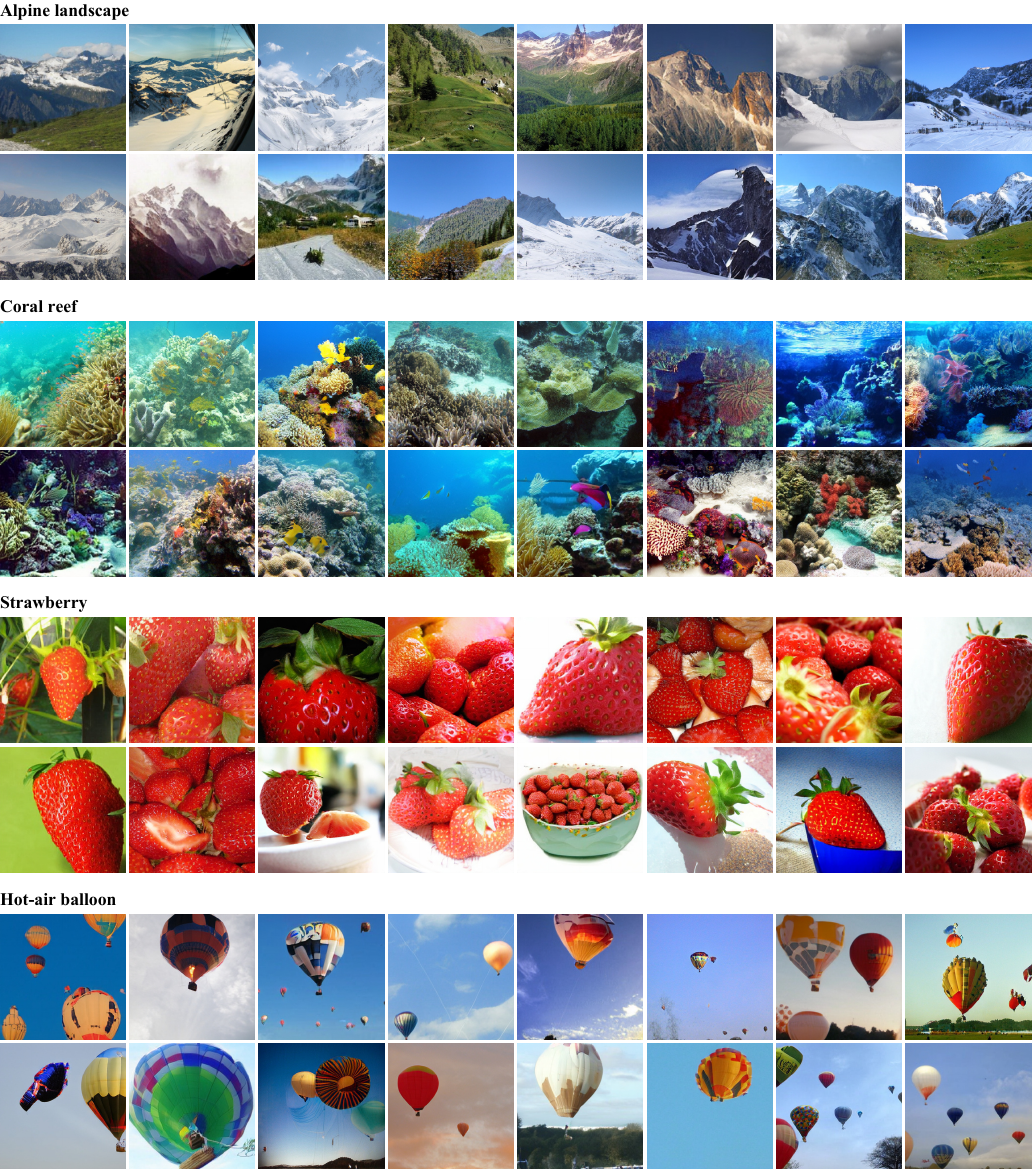}
    \caption{\textbf{Additional class-specific generation with GRNTok and BAR.} Each two-row group shows selected $256\times256$ samples conditioned on the same ImageNet-1K class.}
    \label{fig:app_generation_cropped_3}
\end{figure*}

\begin{figure*}[p]
    \centering
    \includegraphics[width=\textwidth]{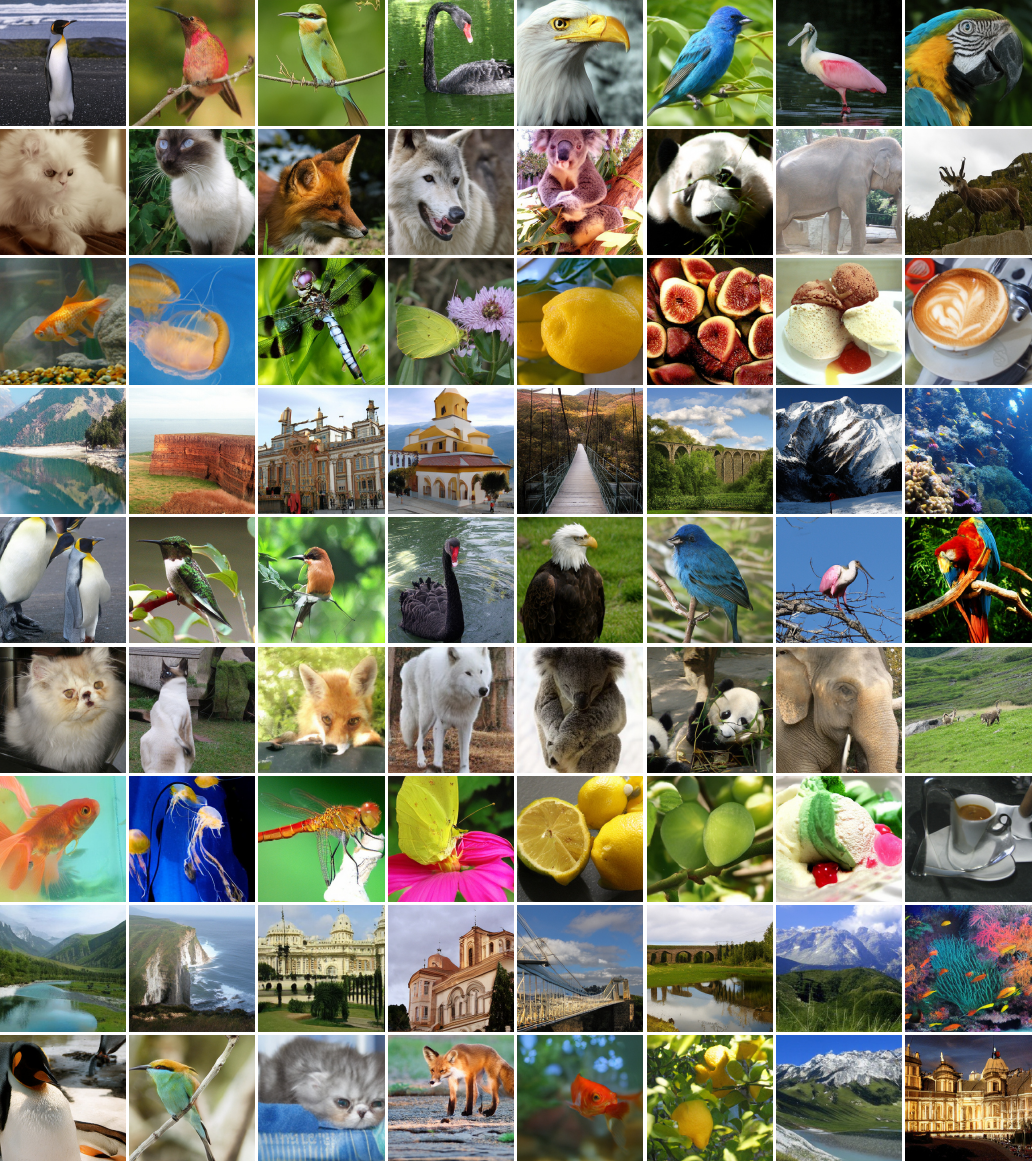}
    \caption{\textbf{Class-conditional generation with 36-bit GRNTok and MaskGIT.} Selected $256\times256$ samples across ImageNet-1K classes.}
    \label{fig:app_generation_cropped_4}
\end{figure*}

\begin{figure*}[p]
    \centering
    \includegraphics[width=\textwidth]{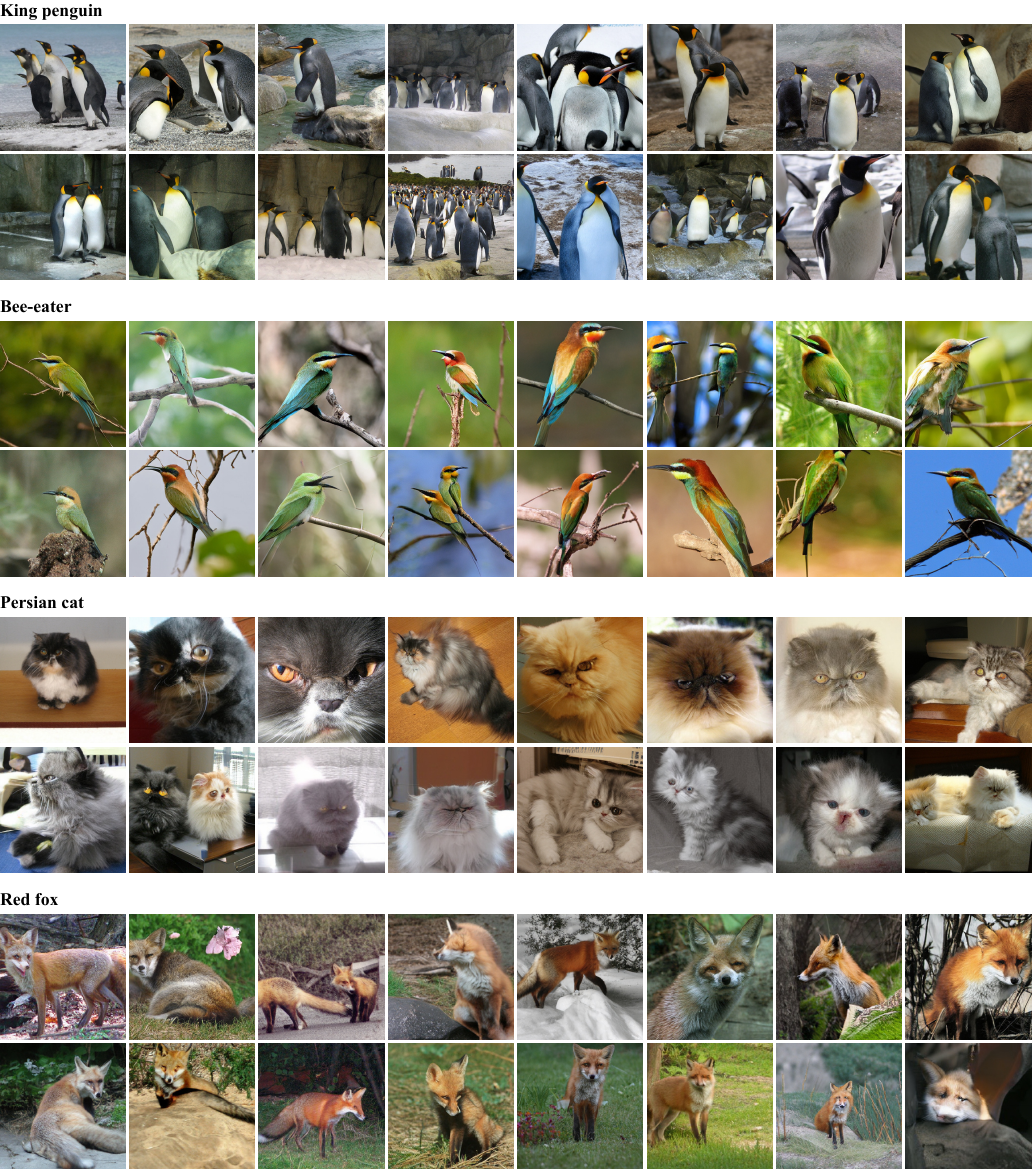}
    \caption{\textbf{Class-specific generation with 36-bit GRNTok and MaskGIT.} Selected $256\times256$ samples are grouped by ImageNet-1K class, with two rows per class.}
    \label{fig:app_generation_cropped_5}
\end{figure*}

\begin{figure*}[p]
    \centering
    \includegraphics[width=\textwidth]{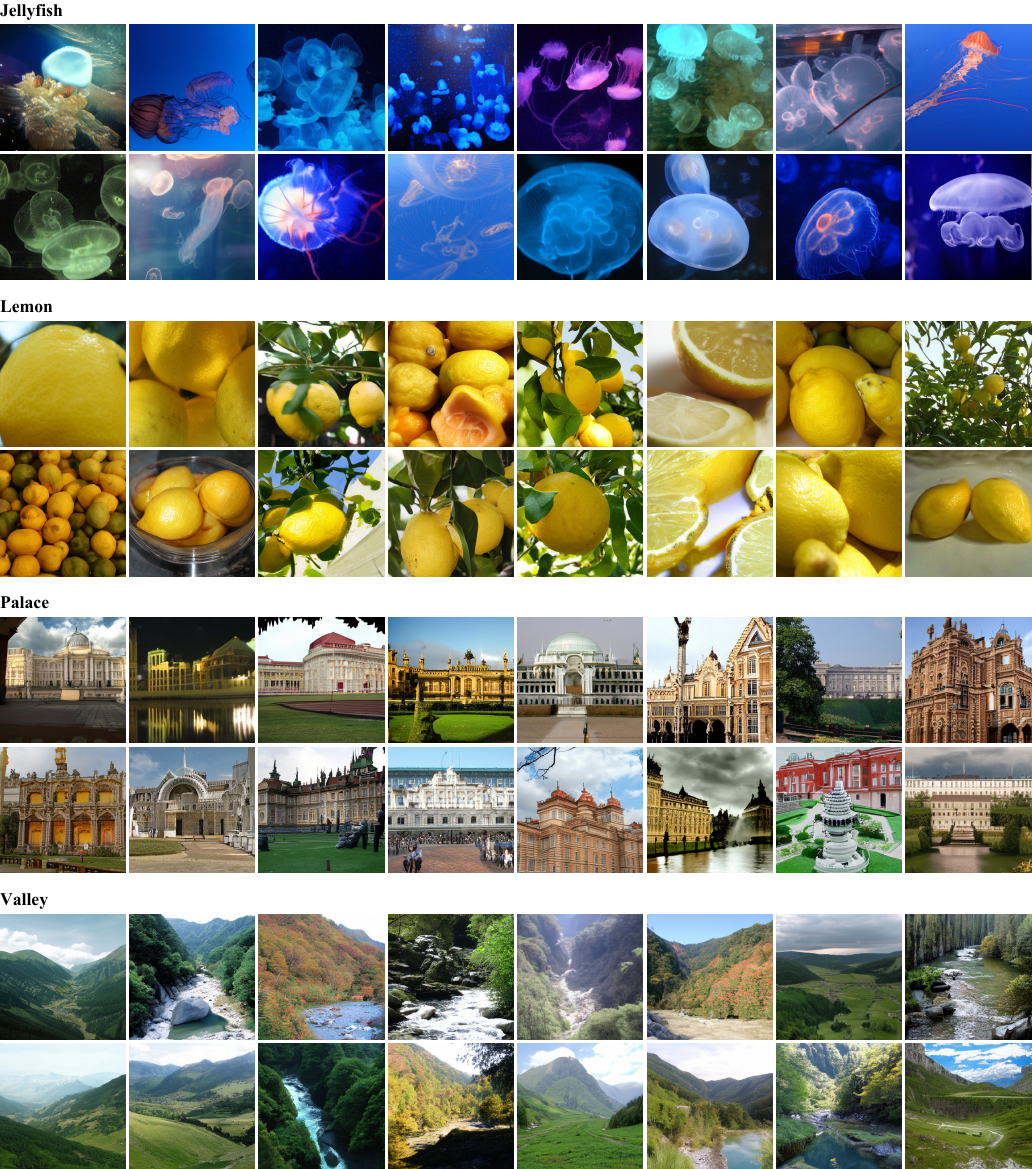}
    \caption{\textbf{Additional class-specific generation with 36-bit GRNTok and MaskGIT.} Each two-row group shows selected $256\times256$ samples conditioned on the same ImageNet-1K class.}
    \label{fig:app_generation_cropped_6}
\end{figure*}

We present qualitative results on ImageNet-1K
at $256\times256$ resolution.
Figures~\ref{fig:app_reconstruction_group1}--\ref{fig:app_reconstruction_group4}
show 64-bit GRNTok reconstructions across diverse objects
and scenes, alongside comparisons at 18, 36, and 64 bits
per patch with enlarged details.
Figures~\ref{fig:app_intervention_group1}--\ref{fig:app_intervention_group4}
illustrate depth-wise and spatial routing interventions:
progressive replacement of early routing decisions
transitions between source and target content, while
regional replacement enables spatially selective
composition, with pixel pasting provided for comparison.
Finally,
Figures~\ref{fig:app_generation_cropped_1}--\ref{fig:app_generation_cropped_6}
present class-conditional samples from BAR
and MaskGIT trained on 36-bit GRNTok representations,
including both cross-category galleries and
class-specific groups to illustrate variation across
and within categories.

\clearpage

\clearpage

\clearpage

\clearpage

\clearpage

\clearpage

{
    \small
    \bibliographystyle{grntok-refs}
    \bibliography{references}
}

\end{document}